\documentclass[10pt,twocolumn,letterpaper]{article}
\usepackage{arxiv}
\usepackage{amsmath,amssymb,graphicx,booktabs}
\usepackage[dvipsnames]{xcolor}
\usepackage[numbers,sort&compress]{natbib}
\usepackage[hyphens]{url}
\usepackage{colortbl,tabularx}
\usepackage{microtype}
\definecolor{oursblue}{rgb}{0.91,0.95,1.00}
\definecolor{reuseorange}{RGB}{172,104,62}
\definecolor{reusecyan}{RGB}{90,150,153}

\definecolor{linkblue}{rgb}{0.21,0.49,0.74}
\usepackage[pagebackref,breaklinks,colorlinks,allcolors=linkblue,bookmarksnumbered,
            bookmarksopen,bookmarksopenlevel=1]{hyperref}
\usepackage{bookmark}
\makeatletter
\ExplSyntaxOn
\cs_new_eq:NN \preprint_url:n \url@
\cs_set_protected:Npn \url@ #1
  { \tl_trim_spaces_apply:nN {#1} \preprint_url:n }
\ExplSyntaxOff
\makeatother
\newcommand{\CSTmetrics}{Appendix~\ref{sec:app_evaluation_metrics}}
\newcommand{\CSTstudy}{Table~\ref{tab:user_study}}

\newcommand{\PaperTitle}{When Local Matches Conflict:\texorpdfstring{\\}{ }Rethinking Feature Reuse in Diffusion Style Transfer}
\newcommand{\PaperShortTitle}{C$^2$Style}

\newcommand{\PaperAffiliations}{}
\newcommand{\PaperEmail}{}
\newcommand{\PaperAuthors}{%
	Zihan Li\,\textsuperscript{\mdseries 1}\quad
	Jiahao Kong\,\textsuperscript{\mdseries 1}\quad
	Zhihan Ren\,\textsuperscript{\mdseries 2}\quad
	Zhihao Zhao\,\textsuperscript{\mdseries 1}\quad
	Lijun He\,\textsuperscript{\mdseries 2}\thanks{%
		\,Corresponding author.\par
		\noindent\textsuperscript{1}\,Shandong University\quad
		\textsuperscript{2}\,Xi'an Jiaotong University}%
}

\title{\PaperTitle}
\author{\PaperAuthors}
\date{}
\hypersetup{pdftitle={\PaperTitle},
	pdfauthor={Zihan Li, Jiahao Kong, Zhihan Ren, Lijun He}}

\patchcmd{\abstract}{\vspace*{12pt}}{\vspace*{4pt}}{}{}
\patchcmd{\endabstract}{\vspace*{12pt}}{\vspace*{0pt}}{}{}

\begin{document}
\maketitle
\begin{abstract}

	Style transfer aims to render a content image in the visual style of
	a reference image while preserving the original content structure.
	A style reference can include different local colors and textures. Independent feature matching may assign the same reference features
	to dissimilar content regions, causing texture leakage and semantic
	confusion between foreground and background.
	To mitigate this confusion, we introduce C$^2$Style, a training-free
	diffusion framework that refines local reference assignments
	within and across stylization rounds.
	Its \textbf{Conflict-Aware Matching (CAM)} module
	calibrates reference affinities and penalizes shared assignments between
	feature-dissimilar content locations. Its \textbf{Position-Consistent Matching (PCM)}
	module uses previously accepted matches to discourage displacement of
	each reference feature across rounds. We also introduce the cross-region sharing rate (CSR) to
	quantify reference patch sharing between foreground and
	background in stylized images.
	On 900 image pairs, C$^2$Style achieves the lowest ArtFID
	(28.726) and CFSD (0.628) among eight methods.
	Visual comparisons show less texture leakage across
	object boundaries. Code is available at:\url{ https://github.com/zli147783/C-2Style}

\end{abstract}

\section{Introduction}
\label{sec:intro}
Image style transfer aims to combine the spatial structure
of a content image with the colors and textures of a
reference image~\cite{gatys2016image,johnson2016perceptual,
	huang2017adain,deng2022stytr2,chung2024styleid}.
\begin{figure}[t!]
	\centering
	\includegraphics[width=\columnwidth]{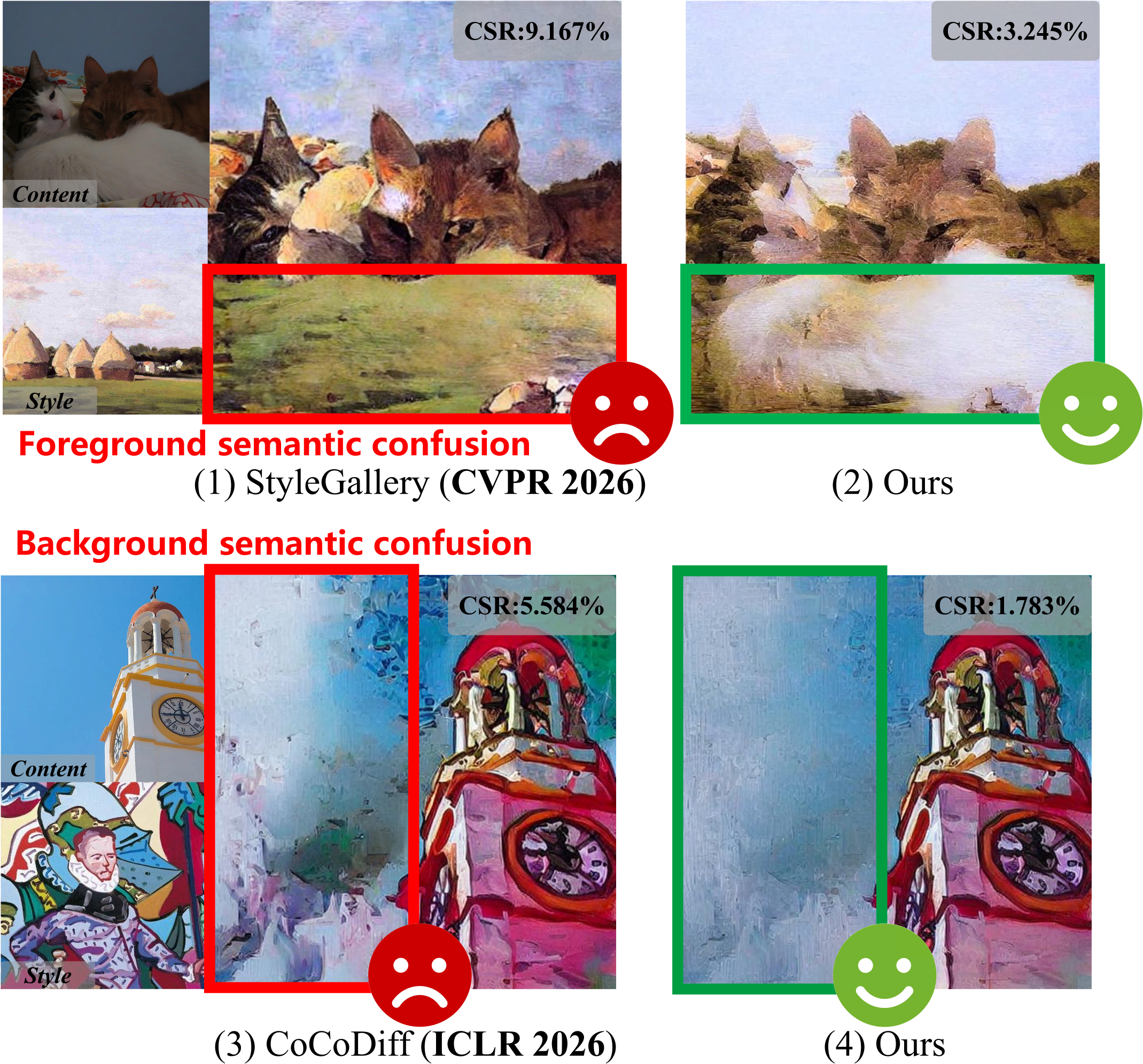}
	\caption{\textbf{Semantic confusion between foreground
			and background.}
		\textcolor{red}{Red boxes} highlight texture leakage
		in StyleGallery (1) and CoCoDiff (3).
		\textcolor{green!50!black}{Green boxes} mark the
		corresponding regions in C$^2$Style (2, 4).
		The cross-region sharing rate (CSR, $\downarrow$)
		measures reference sharing across foreground and
		background over the full output image.}
	\label{fig:intro_sgga}
\end{figure}
Early approaches to style transfer with diffusion
models~\cite{ho2020ddpm,song2021ddim,rombach2022ldm}
encoded the reference style through textual
inversion~\cite{zhang2023inst,ahn2024dreamstyler}
or adapted the denoising network to disentangle
style from content~\cite{wang2023stylediffusion}.
Both strategies required separate optimization
for each reference image. In parallel, training-free methods guided diffusion sampling with content and style losses~\cite{kwon2023diffuseit}
or blended intermediate features during
denoising~\cite{jeong2023diffstyle}. Subsequent studies~\cite{chung2024styleid,hertz2024stylealigned,
	jeong2024visualstyle} incorporated keys and values from
a style reference into the self-attention layers of
pretrained latent diffusion models (LDMs).
More recent methods guide local style transfer by
aligning semantically related regions~\cite{shang2025scsa,
	he2026stylegallery}.
At a finer scale, several approaches compare local
descriptors to select a reference feature for each
spatial location~\cite{nie2026cocodiff,zhang2026ootd}.
When colors and textures vary across a single reference
image, a key question is which content locations should
share the same reference feature.
Independent matching, however, may assign the same
reference feature to locations with dissimilar content
descriptors.
Such sharing can cause textures to leak across object
boundaries, leading to \emph{semantic confusion} between
foreground and background.
As shown in Fig.~\ref{fig:intro_sgga}, a grassy texture
appears on the cat's white fur in (1), while irregular
patches of color disrupt the otherwise uniform sky in (3).
Prior work has addressed the overuse of reference
patches~\cite{gu2018reshuffle} and the repetitive
artifacts it can produce~\cite{Hong_2023_ICCV}.
Reuse counts alone, however, cannot distinguish sharing
within a region from sharing between foreground and
background.
To quantify the latter, we introduce the cross-region
sharing rate (CSR), reported for each stylized image
in Fig.~\ref{fig:intro_sgga}.

Such sharing can occur even when individual
matches appear reliable.
Some reference descriptors exhibit high similarity to
many content locations, making them more likely to be
selected repeatedly.
Whether these locations should share the same texture,
however, also depends on their similarity to one another.
This suggests that matching should account for both
the selectivity of reference descriptors and the
similarity between content locations sharing them.

Texture placement can also drift across stylization
rounds.
As stylization alters the appearance of the content
image, recomputing correspondences~\cite{nie2026cocodiff}
may assign the same reference feature to different
regions across rounds.
As illustrated in Fig.~\ref{fig:detail}, green stripes
along the clock tower gradually extend into the
surrounding sky, weakening the distinction between
foreground and background.
Previously accepted correspondences can therefore
provide spatial guidance for subsequent matching.

Motivated by these observations, we introduce C$^2$Style,
a training-free framework for diffusion-based style transfer.
At its core is Calibrated and Consistent Matching (CCM),
which jointly refines local correspondences within each
stylization round and stabilizes texture placement across
rounds.
Our main contributions are summarized as follows.

\begin{itemize}
    \setlength{\itemsep}{2pt}\setlength{\parsep}{0pt}
	\item We present C$^2$Style to mitigate semantic
	confusion between foreground and background while
	preserving local textures from the reference image.
	We further introduce CSR to quantify reference patch
	sharing between these regions in stylized images.
	
	\item We propose Conflict-Aware Matching (CAM) to
	alleviate texture leakage across object boundaries.
	CAM employs neighborhood calibration to reduce the
	selection bias toward reference descriptors that
	exhibit high similarity to many content locations.
	It further penalizes assignments that map content
	locations with dissimilar features to the same
	reference feature.
	
	\item We develop Position-Consistent Matching (PCM)
	to mitigate texture drift across stylization rounds.
	For each reference feature, PCM uses its previously
	accepted matches as spatial support to guide subsequent
	correspondence estimation, helping maintain the
	distinction between foreground and background.
\end{itemize}

\section{Related Work}
\label{sec:formatting}

\subsection{Neural Style Transfer via Diffusion Models}
Diffusion-based style transfer methods differ in how
they represent the reference style and use it to guide
denoising.
One line of work requires separate optimization for
each reference image.
Textual inversion methods encode style in a learned
text embedding~\cite{zhang2023inst} or in separate
embeddings for different denoising
stages~\cite{ahn2024dreamstyler}.
StyleDiffusion~\cite{wang2023stylediffusion} adapts
the pretrained denoising network using a loss computed
from CLIP features to disentangle style from content. To avoid separate optimization for each reference image,
other methods train encoders to disentangle style from
semantic content~\cite{qi2024deadiff,gao2024styleshot}.
CSGO~\cite{xing2025csgo} injects content and style
features separately, supporting stylization guided by
either images or text.
In the latter setting, StyleAdapter~\cite{wang2025styleadapter}
uses separate attention branches for text and style
features, while StyleStudio~\cite{lei2025stylestudio}
employs a negative reference image to control which
style elements are transferred.

Pretrained diffusion models can also transfer style
without further training.
DiffuseIT~\cite{kwon2023diffuseit} guides sampling
with losses computed from visual features, while
StyleSSP~\cite{xu2025stylessp} refines the initial
latent through negative guidance during inversion
and frequency filtering.
Other methods inject bottleneck features to transfer
content~\cite{jeong2023diffstyle} or spatial features
and attention maps to preserve the input layout in
image translation~\cite{tumanyan2023plug}.
In LDMs, style transfer can be achieved by replacing
attention keys and values with those from the reference
image~\cite{chung2024styleid,jeong2024visualstyle}
or by sharing attention across images~\cite{hertz2024stylealigned}.
Attention Distillation~\cite{zhou2025attentiondistillation}
uses dense attention to construct targets for latent
optimization, whereas OOTD~\cite{zhang2026ootd}
constructs distillation targets by selecting the most
similar style token for each content location.
C$^2$Style refines spatial correspondences to control
which locations share a reference feature and to
stabilize texture placement across stylization rounds.
\begin{figure*}[t!]
	\centering
	\includegraphics[width=0.75\textwidth]{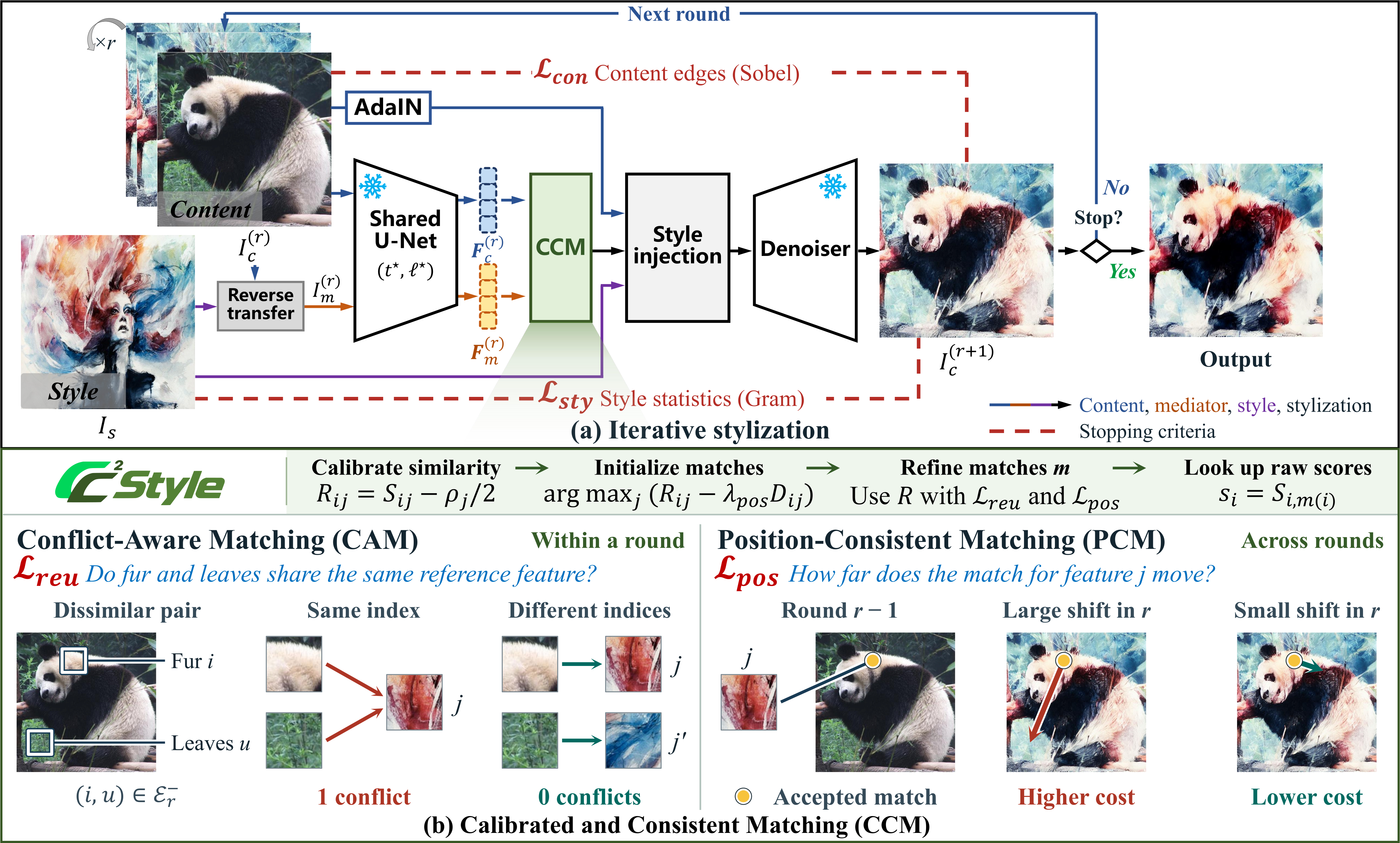}
	\caption{\textbf{Overview of C$^2$Style.}
		(a) Reverse transfer constructs a mediator with the content appearance
		and reference layout. CCM matches content and mediator locations using
		frozen diffusion descriptors to guide style injection. Content and style
		criteria determine whether to continue to the next stylization round.
		(b) CAM combines neighborhood-calibrated affinities with a penalty on
		shared reference assignments between content locations connected in a
		dissimilarity graph built from the original content descriptors.
		PCM penalizes displacement from previously accepted content locations
		associated with the same reference index. Joint discrete refinement
		yields the final indices $m$, which select cached reference features.
		The corresponding raw cosine scores $s$ are retrieved from $S$ and
		determine injection eligibility and weight.}
	\label{fig:big_pic}
\end{figure*}

\subsection{Correspondence in Style Transfer}

Feature transforms align global statistics of content
and style features~\cite{huang2017adain,li2017universal}.
STROTSS~\cite{kolkin2019strotss} uses relaxed optimal
transport to match feature distributions while preserving
similarities among content locations.
Attention mechanisms provide local control by weighting
reference features for each content location~\cite{park2019sanet,
	liu2021adaattn,deng2022stytr2}.

DINO~\cite{caron2021dino} and DIFT~\cite{tang2023dift}
provide dense descriptors for semantic matching.
Diffusion features can be combined with DINOv2
descriptors~\cite{zhang2023tale} or aggregated across
layers and timesteps~\cite{luo2023hyperfeatures}.
Geometric cues further help resolve ambiguities in
object orientation~\cite{zhang2024telling}.
For local stylization, SCSA~\cite{shang2025scsa}
restricts attention to semantically corresponding
regions, while StyleGallery~\cite{he2026stylegallery}
adaptively matches content and reference regions.
At a finer scale, CoCoDiff~\cite{nie2026cocodiff}
independently selects the reference match with the
highest cosine similarity for each content location.

Prior work has addressed repetitive textures by
discouraging excessive patch reuse~\cite{gu2018reshuffle}
or balancing local and global style according to
pattern repeatability~\cite{Hong_2023_ICCV}.
In feature matching, excessive reuse can arise from
hubness, where certain descriptors rank among the
nearest neighbors of many queries~\cite{radovanovic2010hubs}.
To reduce this bias, CAM adapts local
scaling~\cite{conneau2018word} to calibrate matching
scores.
It further penalizes assignments that map locations
with dissimilar original content descriptors to the
same reference index.

Temporal consistency has been explored through losses
between consecutive stylized frames~\cite{huang2017videostyle}
and cycle consistency in correspondence
learning~\cite{wang2019cycle}.
C$^2$Style addresses consistency across stylization
rounds of the same image.
For each reference feature, PCM favors content
locations near its accepted matches from the
preceding round.

\section{Method}
\subsection{Framework Overview}
Given a content image $I_c^{(0)}$ and a style reference $I_s$,
our goal is to transfer local reference appearance while mitigating
foreground and background semantic confusion.
C$^2$Style addresses this problem by refining correspondences
within a frozen latent diffusion framework. CAM
calibrates candidate affinities and discourages feature-dissimilar
content locations from sharing the same reference index. PCM
regularizes the placement of each reference feature using accepted
correspondences from the preceding stylization round.
At round \(r\), we construct an appearance-aligned mediator from \(I_s\) and the current content input \(I_c^{(r)}\), and extract diffusion features for correspondence estimation \cite{nie2026cocodiff}. CCM uses these descriptors to refine correspondence assignments. The resulting indices select cached reference features, while the corresponding raw cosine scores control feature injection strength. After generation, content and style criteria determine whether to return the stylized output or reuse it as the input to the next round.

\subsection{Mediator-based feature extraction}
\label{sec:correspondence}

We transfer the current content appearance to the reference layout:
\begin{equation}
	I_m^{(r)}
	=
	\mathcal{T}_{\theta}\left(I_s,I_c^{(r)}\right),
	\label{eq:mediator}
\end{equation}
where $\mathcal{T}_{\theta}$ is a frozen diffusion-based transfer
operator. Mediator coordinates index style features from the
corresponding positions in the fixed reference $I_s$.

We extract diffusion descriptors~\cite{tang2023dift} from
$I_c^{(r)}$ and $I_m^{(r)}$ at the same fixed timestep $t^\star$
and layer $\ell^\star$.
Spatial flattening and row-wise $\ell_2$ normalization yield
$\boldsymbol{F}_c^{(r)}\in\mathbb{R}^{N_c\times d}$ and
$\boldsymbol{F}_m^{(r)}\in\mathbb{R}^{N_m\times d}$,
where $N_c,N_m$ count spatial locations and $d$ is the descriptor
dimension. Their cosine similarity matrix is
\begin{equation}
	\boldsymbol{S}^{(r)}
	=
	\boldsymbol{F}_c^{(r)}
	\left(\boldsymbol{F}_m^{(r)}\right)^\top.
	\label{eq:cosine_similarity}
\end{equation}
We cache the original content descriptors $\boldsymbol{F}_c^{(0)}$ to construct
CAM's fixed sparse graph. Current-round descriptors are recomputed
using a consistent content grid and extraction configuration
across rounds.

\subsection{Calibrated and Consistent Matching}

\noindent\textbf{Conflict-Aware Matching (CAM).}
When dissimilar feature content locations share a reference index,
the transferred textures may obscure the distinction between
foreground and background, causing semantic confusion. To identify potential sharing
conflicts, we use the original normalized content descriptors
$\boldsymbol{F}_c^{(0)}$ to sample undirected pairs $(i,u)$ satisfying
$i<u$ and
$\langle F_{c,i}^{(0)}, F_{c,u}^{(0)}\rangle < \delta_{\mathrm{neg}}$.
The resulting edge set $\mathcal{E}_{\mathrm{base}}^-$ remains fixed
across rounds and defines the pairs considered for the selective
sharing penalty.

For individual matching affinity, let $\mathcal{N}_k^{(r)}(j)$ index
the $k_{\mathrm{eff}}=\min(k,N_c)$ content descriptors most similar
to reference location $j$. We compute cross-image neighborhood similarity as:
\begin{equation}
	\rho_j^{(r)}
	=\frac{1}{k_{\mathrm{eff}}}
	\sum_{u\in\mathcal{N}_k^{(r)}(j)}S_{uj}^{(r)},
	\label{eq:reference_density}
\end{equation}
and define the unary score as:
\begin{equation}
	R_{ij}^{(r)}=S_{ij}^{(r)}-\frac12\rho_j^{(r)}.
	\label{eq:calibrated_similarity}
\end{equation}
This score follows a rescaled reference-side local-scaling
criterion~\cite{conneau2018word}, with the query dependent constant
omitted. Reference descriptors with high similarity to many content locations
receive larger neighborhood corrections, reducing their ranking
advantage during correspondence selection.

\noindent\textbf{Position-Consistent Matching (PCM).}
As stylization changes the content appearance, recomputing
correspondences can shift where a given reference texture is applied.
To discourage large shifts, PCM defines the spatial support for each
reference index $j$ from its accepted matches in the preceding round as
\begin{equation}
	\mathcal{A}_j^{(r-1)}
	= \{x_u \mid u \in \boldsymbol{\Omega}^{(r-1)},
	\ m^{(r-1)}(u) = j\},
	\label{eq:historical_support}
\end{equation}
where $x_u \in [0,1]^2$ is the normalized coordinate of content
location $u$, and $\boldsymbol{\Omega}^{(r-1)}$ contains the content
indices accepted for style injection in round $r-1$.

For a candidate assignment from content location $i$ to reference location $j$, we measure its displacement from the nearest historical support:
\begin{equation}
	D_{ij}^{(r)}=
	\begin{cases}
		\displaystyle\min_{a\in\mathcal{A}_j^{(r-1)}}\|x_i-a\|_2^2,
		&\mathcal{A}_j^{(r-1)}\neq\varnothing,\\[3pt]
		0,&\text{otherwise}.
	\end{cases}
	\label{eq:positional_cost}
\end{equation}
For the first stylization round, we set all spatial costs to zero.

Combining CAM's calibrated affinity with PCM's spatial cost, we define
$B_{ij}^{(r)}=R_{ij}^{(r)}-\lambda_{\mathrm{pos}}D_{ij}^{(r)}$
and initialize the correspondences as
\begin{equation}
	m_{\mathrm{init}}^{(r)}(i)
	=
	\arg\max_j B_{ij}^{(r)}.
	\label{eq:initial_correspondence}
\end{equation}
We refine these assignments under the joint correspondence objective
in Sec.~\ref{sec:losses}, which penalizes conflicting reference sharing
between feature-dissimilar content locations.

Given the resulting correspondence map $m^{(r)}$, we retrieve the
raw cosine score associated with each selected reference location:
\begin{equation}
	s_i^{(r)}
	=
	S_{i,m^{(r)}(i)}^{(r)}.
	\label{eq:raw_matching_score}
\end{equation}
The accepted locations form
$\boldsymbol{\Omega}^{(r)}=\{i\mid s_i^{(r)}\geq\tau_{\mathrm{match}}\}$.
The matching module outputs the correspondence indices $m^{(r)}$
and raw cosine scores $s^{(r)}$ for subsequent style injection.
\begin{figure}[t!]
	\centering
	\includegraphics[width=0.9\columnwidth]{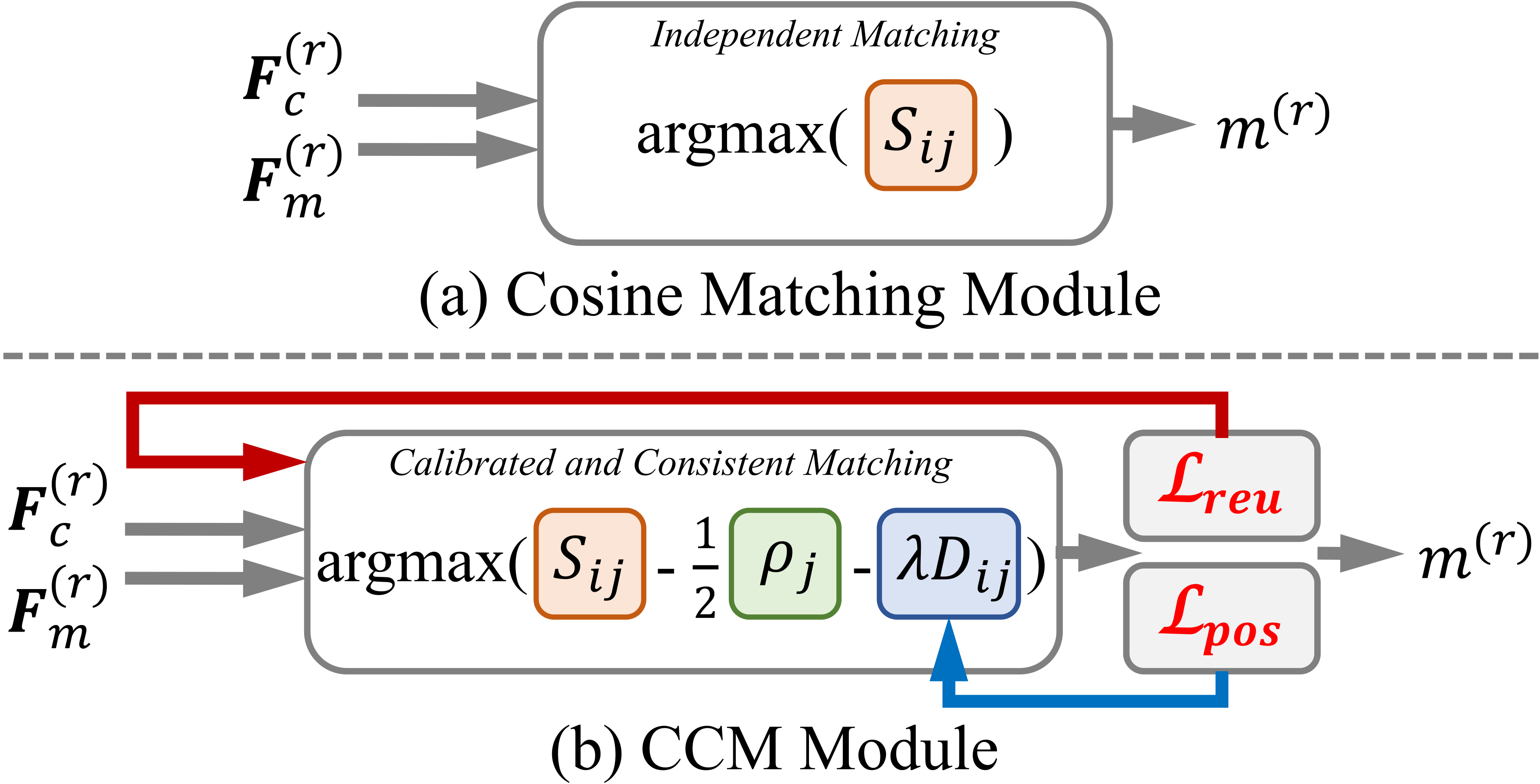}
	\caption{\textbf{Comparison of matching strategies.}
			Our CCM refines independent cosine matches by calibrating
			affinities and penalizing conflicting reference sharing
			and spatial drift across rounds.}
	\label{fig:small}
\end{figure}
\begin{figure*}[t!]
	\centering
	\includegraphics[width=0.80\textwidth]{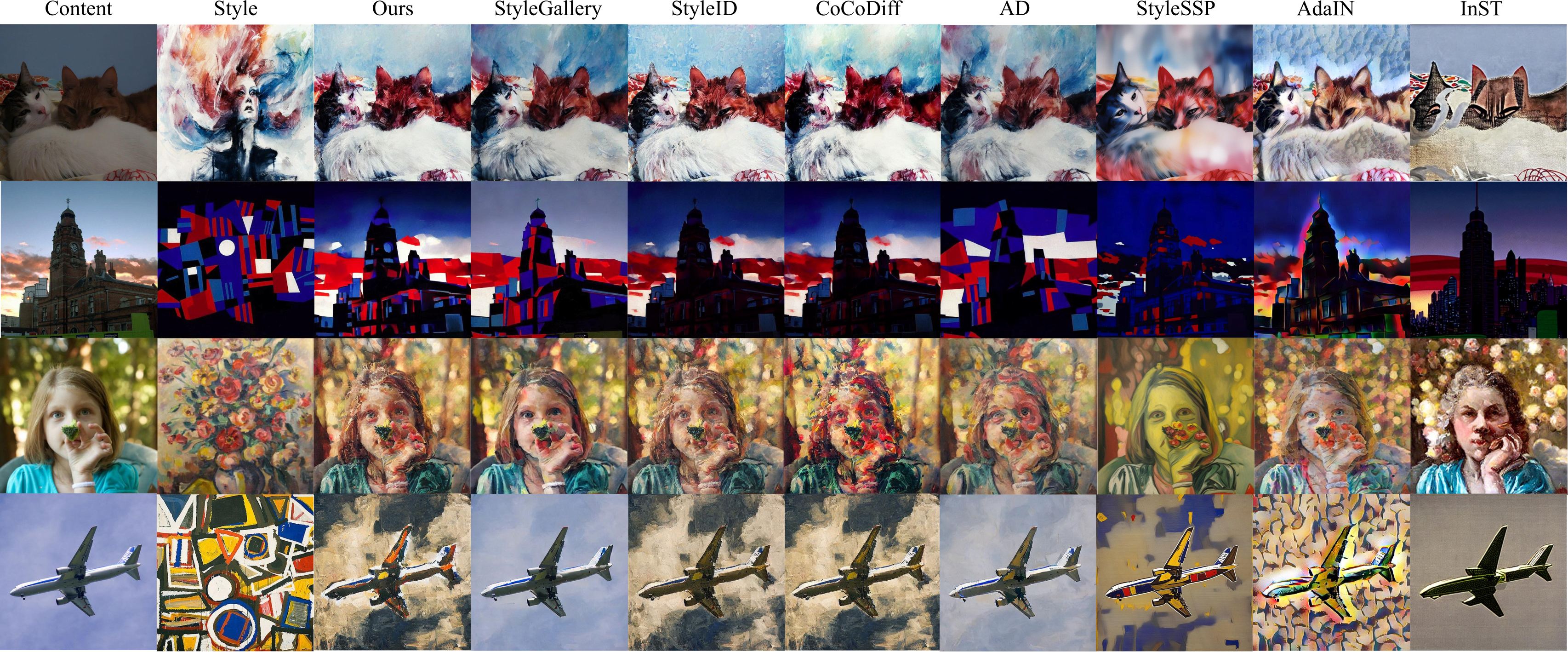}
	\caption{\textbf{Qualitative comparison with representative style transfer methods.}
		In the illustrated examples, StyleGallery and StyleID retain
		foreground and background separation but reproduce reference
		textures less fully, while AdaIN and StyleSSP introduce patterns
		that obscure object boundaries.
		C$^2$Style transfers characteristic reference colors and textures
		while preserving content structure and clearer foreground and background
		distinctions, alleviating semantic confusion under substantial
		stylization.}
	
	\label{fig:qualitative_comparison}
\end{figure*}

\subsection{Correspondence-Guided Stylization}
\label{sec:stylization}

Using the correspondence indices $m^{(r)}$ and raw cosine scores
$s^{(r)}$ produced by CCM, we retrieve the cached reference keys
$K_s[m^{(r)}(i)]$ and values $V_s[m^{(r)}(i)]$
for each accepted content location $i\in\boldsymbol{\Omega}^{(r)}$.
These features guide local style injection with weights proportional
to $(s_i^{(r)})^2$.
AdaIN~\cite{huang2017adain} aligns latent channel statistics
before denoising.

After generation, the content and style criteria in
Sec.~\ref{sec:losses} determine whether another round is needed.
If so and the round budget permits, we set
$I_c^{(r+1)}=I_{\mathrm{out}}^{(r)}$
and retain the final accepted correspondences as PCM's spatial
support for the next round.
Otherwise, we return the current output.
Correspondences are recomputed once per outer round and held fixed
throughout its denoising trajectory, while the reference-feature
cache is shared across rounds.


\subsection{Objectives and Optimization}
\label{sec:losses}

We refine reference assignments by combining calibrated matching
affinity with penalties on conflicting reuse and spatial displacement.

\noindent\textbf{Correspondence Objective.}
Let $\boldsymbol{\Omega}_{\mathrm{init}}^{(r)}$ contain the content
locations whose initial matches pass the raw-cosine threshold.
Restricting $\mathcal{E}_{\mathrm{base}}^-$ to pairs within this set
gives the active graph $\mathcal{E}_r^-$.
CAM penalizes shared reference assignments along these
feature-dissimilar pairs:
\begin{equation}
	\mathcal{L}_{\mathrm{reu}}^{(r)}(m)
	=
	\frac{1}{M_r}
	\sum_{(i,u)\in\mathcal{E}_r^-}
	\mathbf{1}[m(i)=m(u)],
	\label{eq:reuse_loss}
\end{equation}
where $M_r=|\mathcal{E}_r^-|$, and the loss is set to zero for
an empty graph.
PCM encourages each reference feature to remain near its previously
accepted content locations:
\begin{equation}
	\mathcal{L}_{\mathrm{pos}}^{(r)}(m)
	=
	\frac{1}{N_c}
	\sum_{i=1}^{N_c}
	D_{i,m(i)}^{(r)}.
	\label{eq:positional_loss}
\end{equation}
The joint matching objective is
\begin{equation}
	\begin{aligned}
		\mathcal{E}^{(r)}(m)
		={}&
		-\frac{1}{N_c}
		\sum_{i=1}^{N_c} R_{i,m(i)}^{(r)}
		\\
		&+
		\lambda_{\mathrm{reu}}
		\mathcal{L}_{\mathrm{reu}}^{(r)}(m)
		+
		\lambda_{\mathrm{pos}}
		\mathcal{L}_{\mathrm{pos}}^{(r)}(m),
	\end{aligned}
	\label{eq:matching_energy}
\end{equation}
where $\lambda_{\mathrm{reu}},\lambda_{\mathrm{pos}}\geq 0$
control the two penalties.
\begin{figure}[t!]
	\centering
	\includegraphics[width=0.81\columnwidth]{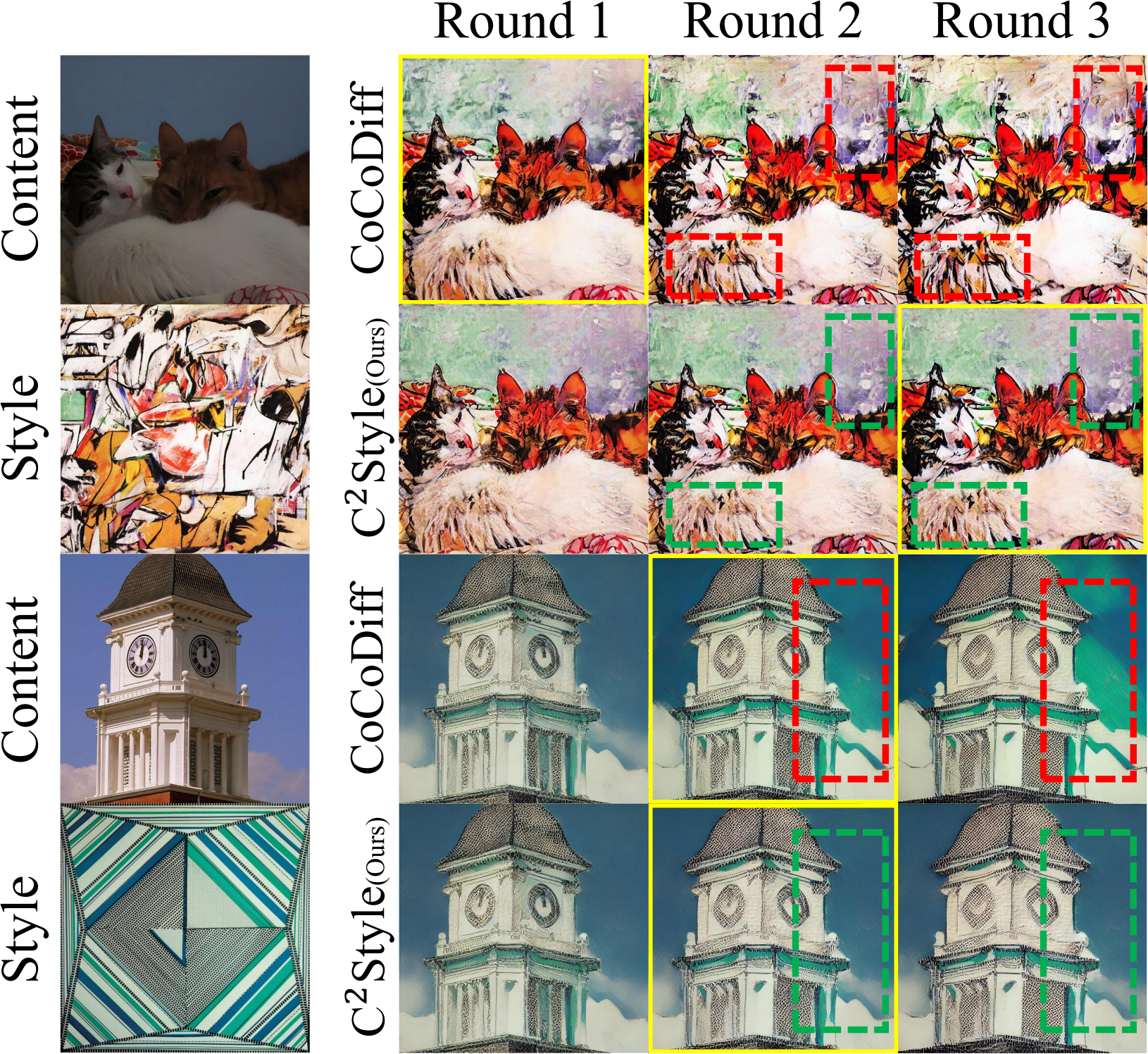}
	\caption{\textbf{Cross-round comparison with CoCoDiff.}
		We compare CoCoDiff and C$^2$Style over three consecutive rounds.
		The \textcolor{yellow!90!black}{yellow frames} mark the outputs
		selected by the stopping criterion.
		CoCoDiff exhibits increasing texture spillover near subject
		boundaries (\textcolor{red}{red boxes}), while C$^2$Style
		transfers reference colors and textures with clearer separation
		between foreground and background
		(\textcolor{green}{green boxes}).}
	\label{fig:detail}
\end{figure}

\noindent\textbf{Discrete Refinement.}
Starting from $m_{\mathrm{init}}^{(r)}$, we sequentially
refine accepted assignments over fixed candidate sets.
All candidates, including the initial matches, satisfy
the raw cosine similarity threshold.
We accept only updates that decrease the energy in
Eq.~\eqref{eq:matching_energy}.
Refinement stops after $Q$ sweeps or a full sweep
without changes.
The final indices select the reference features for injection.

\noindent\textbf{Stylization Criteria.}
Following CoCoDiff~\cite{nie2026cocodiff}, we compare each
output with the original content image using Sobel gradient
magnitudes ($\mathcal{L}_{\mathrm{con}}^{(r)}$) and with
the style reference using feature Gram matrices
($\mathcal{L}_{\mathrm{sty}}^{(r)}$).

\begin{table}[t]
	\centering
	\small
	\setlength{\tabcolsep}{3pt}
	\begin{tabularx}{\linewidth}{Xcccc}
		\toprule
		Method & FID$\downarrow$ & LPIPS$\downarrow$
		& ArtFID$\downarrow$ & CFSD$\downarrow$ \\
		\midrule
		StyleSSP~\cite{xu2025stylessp}
		& 27.142 & 0.623 & 45.674 & 0.732 \\
		StyleID~\cite{chung2024styleid}
		& 22.376 & 0.512 & 35.345 & \underline{0.635} \\
		StyleGallery~\cite{he2026stylegallery}
		& 20.721 & \underline{0.504} & \underline{32.668} & 0.774 \\
		CoCoDiff~\cite{nie2026cocodiff}
		& \underline{19.853} & 0.570 & 32.739 & 0.651 \\
		AD~\cite{zhou2025attentiondistillation}
		& 21.393 & 0.541 & 34.508 & 0.701 \\
		AdaIN~\cite{huang2017adain}
		& 25.057 & 0.612 & 42.004 & 0.714 \\
		InST~\cite{zhang2023inst}
		& 29.112 & 0.665 & 50.136 & 0.839 \\
		\rowcolor{oursblue}
		\textbf{Ours}
		& \textbf{18.189} & \textbf{0.497} & \textbf{28.726} & \textbf{0.628} \\
		\bottomrule
	\end{tabularx}
	\caption{\textbf{Quantitative evaluation results.}
		Lower values are better for all metrics.
		\textbf{Bold} and \underline{underlining} indicate the best and second best results,
		respectively.}
	\label{tab:quantitative_comparison}
\end{table}

\section{Experiment}

\subsection{Experimental Settings}
\label{sec:experimental_settings}

We use frozen Stable Diffusion~v1.4~\cite{rombach2022ldm}
for generation and Stable Diffusion~v2.1 for DIFT feature
extraction~\cite{tang2023dift}.
Each trajectory runs on a single NVIDIA RTX~4090 with
$512\times512$ inputs and a 50-step DDIM schedule
\cite{song2021ddim} with $\eta=0$.
Descriptors from upsampling blocks 1 and 2 are extracted at
$t^\star=261$, averaged over eight stochastic realizations,
$\ell_2$-normalized, and matched separately.
The raw-cosine thresholds are $0.4$ and $0.55$ for the
$32\times32$ and $64\times64$ grids, respectively.

For CAM, we set $k=10$, $\lambda_{\mathrm{reu}}=0.05$,
$\delta_{\mathrm{neg}}=0.2$, and $K_{\mathrm{cand}}=8$,
with at most two refinement sweeps.
The sampled content graph remains fixed across outer rounds.
PCM uses $\lambda_{\mathrm{pos}}=1$ , starting from the second round.
Local K/V injection uses raw-cosine weights
$0.6(s_i^{(r)})^2$ at the final correspondences.
Initial latent AdaIN~\cite{huang2017adain} is enabled.

\noindent\textbf{Dataset.}
We evaluate C$^2$Style using 30 content images
from COCO\cite{lin2014coco} and 30 reference
images from WikiArt\cite{tan2019artgan}, forming 900
fixed content--style pairs. All images are converted to RGB,
center-cropped to squares, and resized to $512\times512$ using
Lanczos interpolation. The same input pairs and preprocessing
are used across compared methods.

\noindent\textbf{Metrics.}
Following prior work~\cite{chung2024styleid,nie2026cocodiff},
we report FID~\cite{heusel2017fid}, LPIPS~\cite{zhang2018lpips}, ArtFID~\cite{wright2022artfid}, and Content Feature Structural
Distance (CFSD)~\cite{chung2024styleid}.
FID measures distributional alignment
with the style references, while LPIPS
and CFSD evaluate perceptual content
fidelity and structural preservation, respectively.
ArtFID~ combines FID and mean
content--output LPIPS as
$\mathrm{ArtFID}=(1+\mathrm{FID})\cdot(1+\mathrm{LPIPS})$
to assess overall style transfer quality.
Lower values indicate better performance for all metrics.

\noindent\textbf{Cross-Region Sharing Rate (CSR).}
Existing metrics do not explicitly measure reference
sharing between foreground and background.
To examine this behavior, we introduce CSR based on
correspondences estimated between the stylized image
and the style reference.
Let $f_j$ and $b_j$ denote the numbers of foreground
and background patches matched to reference patch $j$,
respectively. At each scale, CSR is defined as
\begin{equation}
	\mathrm{CSR}
	= 
	\frac{\sum_j f_j b_j}
	{\sum_j \binom{f_j+b_j}{2}} \cdot 100\%.
	\label{eq:csr}
\end{equation}
A lower CSR indicates a smaller proportion of shared
matches spanning foreground and background.
We report the average across two scales for the
examples in Fig.~\ref{fig:intro_sgga}.
Further details are provided in
\CSTmetrics.
\begin{figure}[t!]
	\centering
	\includegraphics[width=\columnwidth]{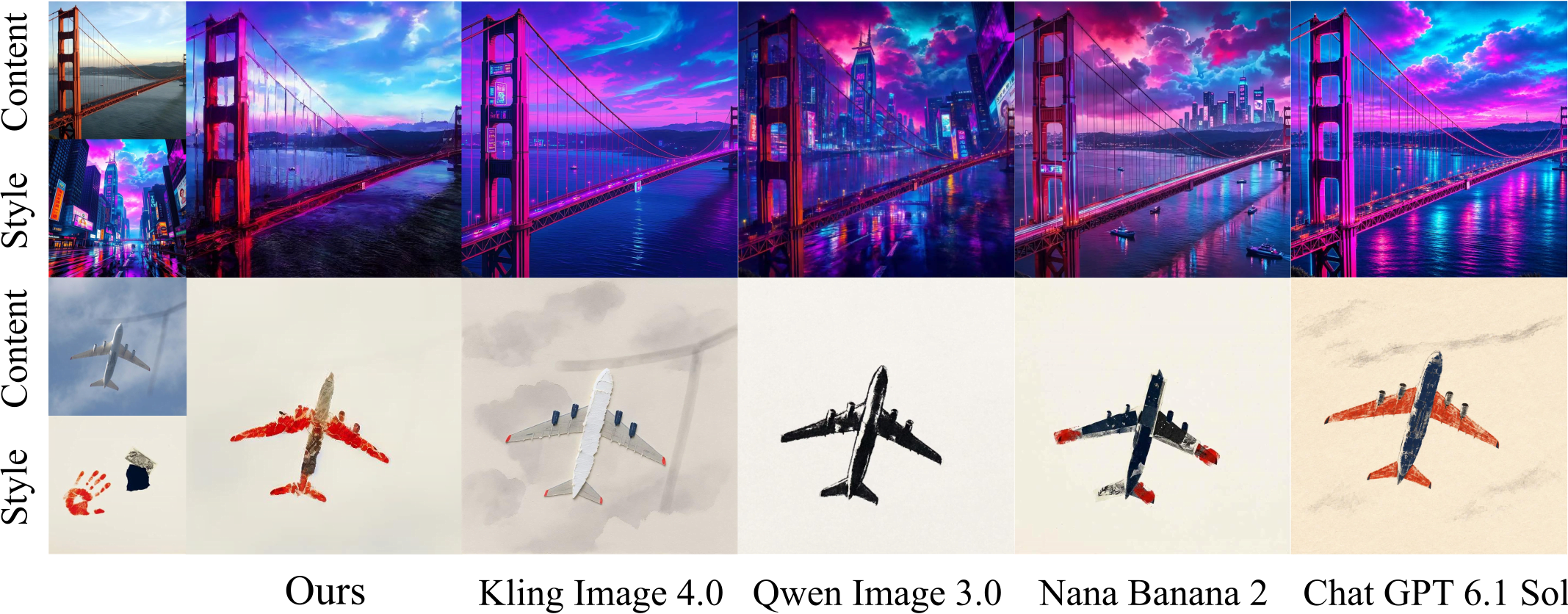}
	\caption{\textbf{Qualitative comparison between C$^2$Style and 
		large-scale generative models.}
		  }
	\label{fig:large_model_comparison}
\end{figure}

\begin{table}[t]
	\centering
	\small
	\begin{tabular*}{0.8\linewidth}{@{\extracolsep{\fill}}lccc@{}}
		\toprule
		Method & Round 1 & Round 2 & Round 3 \\
		\midrule
		CoCoDiff~\cite{nie2026cocodiff}
		& 10.845 & 12.541 & 13.967 \\
		C$^2$Style (Ours)
			& 9.632 & 9.407 & 9.347 \\
		\midrule
		Gap (pp)
		& 1.213
		& 3.134
		& 4.620 \\
		\bottomrule
	\end{tabular*}
	\caption{\textbf{Mean CSR (\%, $\downarrow$) over three stylization rounds.}
		The gap is the mean CSR of CoCoDiff minus that of C$^2$Style,
		in percentage points (pp).}
	\label{tab:csr_rounds}
\end{table}

\subsection{Comparison Results}
\label{sec:comparison_results}
We compare C$^2$Style with seven representative style transfer
methods: StyleSSP~\cite{xu2025stylessp},
StyleID~\cite{chung2024styleid},
StyleGallery~\cite{he2026stylegallery},
CoCoDiff~\cite{nie2026cocodiff},
Attention Distillation (AD)~\cite{zhou2025attentiondistillation},
AdaIN~\cite{huang2017adain}, and
InST~\cite{zhang2023inst}.
We assess style fidelity, content preservation,
and the separation of foreground and background.

\noindent\textbf{Qualitative Comparisons.}
As shown in Fig.~\ref{fig:qualitative_comparison},
several baselines either fail to fully reproduce
reference textures or allow them to spread across
object boundaries.
C$^2$Style captures the reference colors and textures
while reducing semantic confusion between foreground
and background.
Across three stylization rounds (Fig.~\ref{fig:detail}),
texture leakage becomes more pronounced in
CoCoDiff~\cite{nie2026cocodiff}, whereas C$^2$Style
maintains clearer object boundaries. Additional examples of adaptive round selection
are provided in Appendix~\ref{sec:adaptive_round_selection}
(Fig.~\ref{fig:round_selection}).

\noindent\textbf{Quantitative Comparisons.}
C$^2$Style achieves the lowest scores on all four metrics
across 900 fixed image pairs
(Table~\ref{tab:quantitative_comparison}).
Its ArtFID of 28.726 is 12.07\% lower than the best
baseline score of 32.668 (StyleGallery~\cite{he2026stylegallery}).
Compared with CoCoDiff~\cite{nie2026cocodiff}, C$^2$Style
reduces FID from 19.853 to 18.189 and LPIPS from 0.570
to 0.497, improving both components of ArtFID.
CFSD also decreases from 0.651 to 0.628, indicating
better structural preservation.
Table~\ref{tab:csr_rounds} further compares mean CSR
across three stylization rounds.
While CSR increases from 10.845\% to 13.967\% for
CoCoDiff, it decreases slightly from 9.632\% to
9.347\% for C$^2$Style.
This trend suggests that C$^2$Style limits reference
sharing between foreground and background during
repeated stylization, consistent with the visual
results in Fig.~\ref{fig:detail}.

\noindent\textbf{User Study.}
In a blind study, 30 participants compare C$^2$Style
with four baselines on 30 randomly sampled image pairs.
Each trial presents the content image and style reference
alongside five unlabeled outputs in random order.
Participants select their preferred output separately
for style fidelity, content preservation, and separation
between foreground and background. C$^2$Style leads on all three criteria in
Table~\ref{tab:user_study}, receiving 31.7\% of
votes for foreground and background separation
compared with 20.6\% for CoCoDiff.

\begin{table}[t]
	\centering
	\small
	\setlength{\tabcolsep}{4pt}
	\renewcommand{\arraystretch}{1.0}
	\begin{tabularx}{\linewidth}{Xcccc}
		\toprule
		Baseline
		& Style $\uparrow$
		& Content $\uparrow$
		& FG--BG $\uparrow$
		& Avg. $\uparrow$ \\
		\midrule
		AD~\cite{zhou2025attentiondistillation}          & 0.201 & 0.139 & 0.128 & 0.156 \\
		StyleID~\cite{chung2024styleid}     & 0.146 & 0.232 & 0.190 & 0.189 \\
		StyleGallery~\cite{he2026stylegallery} & 0.204 & 0.186 & 0.160 & 0.183 \\
		CoCoDiff~\cite{nie2026cocodiff}     & 0.198 & 0.203 & 0.206 & 0.202 \\
		\rowcolor{oursblue}
		\textbf{Ours}         & \textbf{0.251}
		& \textbf{0.240}
		& \textbf{0.317}
		& \textbf{0.269} \\
		\bottomrule
	\end{tabularx}
	\caption{\textbf{User study selection rates across five methods}
		Each row reports the fraction of selections for each method}
	\label{tab:user_study}
\end{table}

\noindent\textbf{Comparison with Large Generative Models.}
Fig.~\ref{fig:large_model_comparison} compares C$^2$Style
with four generalist image generation models.
In the bridge example, some models introduce buildings
from the reference cityscape into the background.
C$^2$Style captures the reference colors while preserving
the original scene layout.
In the airplane example, C$^2$Style transfers the distinctive
red texture of the handprint to the wings while retaining
the aircraft's silhouette.

\subsection{Model Analysis}
\subsubsection{Ablation Studies}

We evaluate CAM and PCM individually and jointly against
the \textit{Cosine Matching} baseline (Table~\ref{tab:component_ablation}).
CAM alone improves all four metrics over the baseline,
achieving the lowest FID and ArtFID.
Applying PCM alone increases LPIPS and CFSD, despite
modest improvements in FID and ArtFID.
With CAM enabled, PCM reduces LPIPS from 0.522 to 0.497
and CFSD from 0.634 to 0.628.
The full model achieves the best content preservation
across both metrics, at the cost of a higher ArtFID
than CAM alone.

\begin{table}[t]
	\centering
	\small
	\setlength{\tabcolsep}{4pt}
	\begin{tabularx}{\linewidth}{Xrrrr}
		\toprule
		Configuration & FID$\downarrow$ & LPIPS$\downarrow$
		& ArtFID$\downarrow$ & CFSD$\downarrow$ \\
		\midrule
		Cosine Matching  & 19.853 & 0.570 & 32.739 & 0.651 \\
		w/o CAM          & 19.193 & 0.583 & 31.966 & 0.672 \\
		w/o PCM          & \textbf{17.003} & \underline{0.522} & \textbf{27.401} & \underline{0.634} \\
		\rowcolor{oursblue}C$^2$Style (full) & \underline{18.189} & \textbf{0.497} & \underline{28.726} & \textbf{0.628} \\
		\bottomrule
	\end{tabularx}
	\caption{Component ablation of C$^2$Style.}
	\label{tab:component_ablation}
\end{table}
\begin{figure}[t!]
	\centering
	\includegraphics[width=\columnwidth]{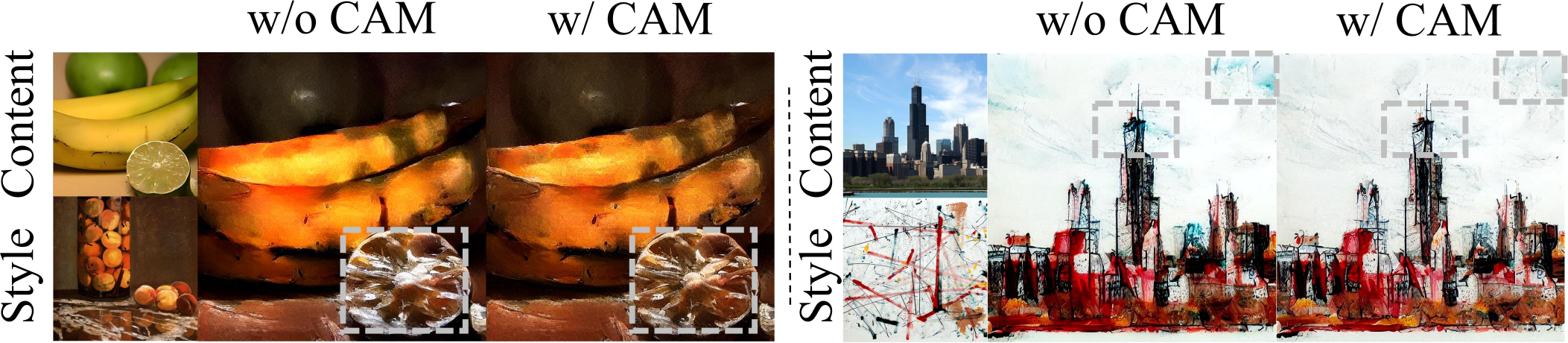}
	\caption{\textbf{Effect of Conflict-Aware Matching.}
		Results with and without CAM are shown for two pairs of
		content and style images.
		CAM limits texture spillover across object boundaries while
		retaining reference colors and textures, helping reduce
		semantic confusion between foreground and background.
	}
	\label{fig:cam}
\end{figure}
\begin{figure}[t!]
	\centering
	\includegraphics[width=0.95\columnwidth]{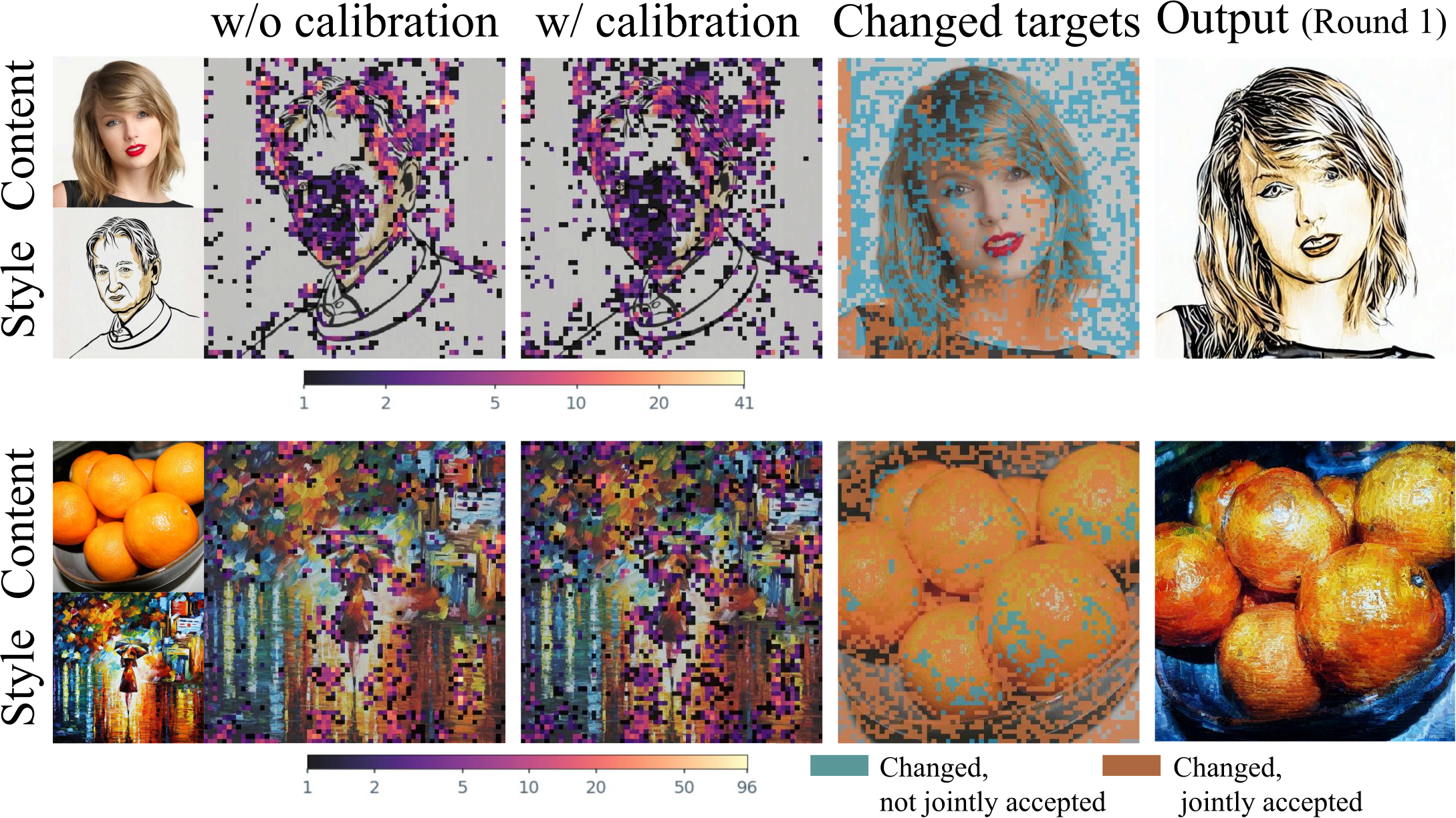}
	\caption{\textbf{Reference reuse and correspondence changes.}
		Heatmaps compare matching without and with neighborhood calibration.
		At each content location, the heatmap value is the number of content
		locations assigned to its selected reference index.
		\textcolor{reuseorange}{Orange} marks changed correspondences
		accepted under both settings;
		\textcolor{reusecyan}{cyan} marks the remaining changed correspondences.
		}
	\label{fig:reference_reuse}
\end{figure}
\subsubsection{Analysis of Conflict-Aware Matching}

CAM alone achieves the lowest FID and ArtFID among
the four configurations (Table~\ref{tab:component_ablation}).
With PCM enabled, adding CAM reduces CFSD from
0.672 to 0.628.
As shown in Fig.~\ref{fig:cam}, CAM limits texture
leakage across object boundaries while largely preserving
the overall color palette.
The sliced lime stands out more clearly against the
tabletop, and fewer blue strokes appear in the sky
around the tower.

\noindent\textbf{Effect of Neighborhood Calibration.}
We examine reference reuse in the first stylization
round, when PCM is inactive.
In Fig.~\ref{fig:reference_reuse}, several frequently
selected reference features receive fewer matches
after calibration.
At the content locations marked in orange, both the
original and the new matches satisfy the same threshold
on raw cosine similarity, yet calibration changes which
reference feature is injected. Appendix~\ref{sec:cam_ablation} examines the individual
contributions of neighborhood calibration and the sharing
penalty.

\subsubsection{Analysis of Position-Consistent Matching}

\begin{figure}[t!]
	\centering
	\includegraphics[width=\columnwidth]{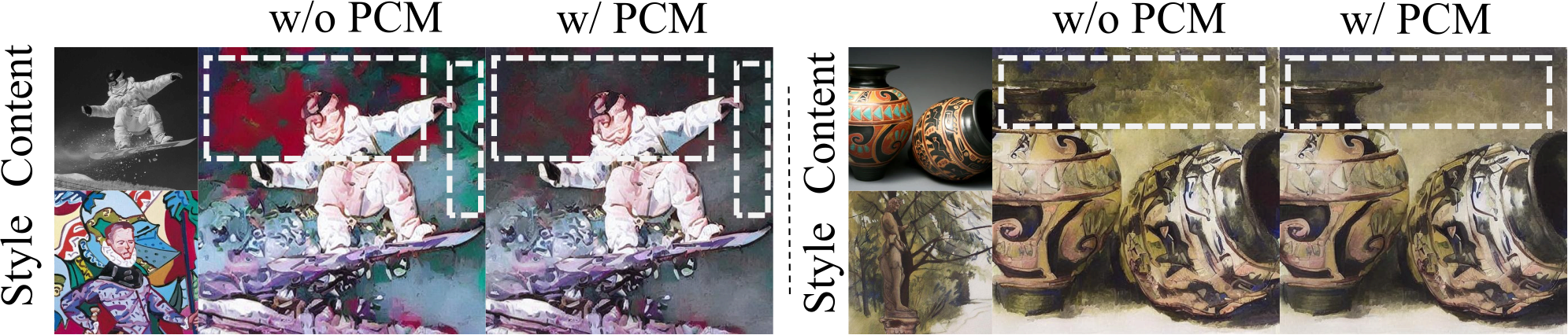}
	\caption{\textbf{Effect of Position-Consistent Matching.}
		We compare results with and without PCM on two image pairs.
		PCM stabilizes texture placement across rounds, helping
		preserve the semantic distinction between foreground
		and background.}
	\label{fig:PCM}
\end{figure}
During iterative stylization, changes in content appearance
can shift a reference feature's assignments to distant content
regions. Such drift may spread textures across subject boundaries
and weaken the distinction between foreground and background.

\noindent\textbf{Effect of Historical Spatial Support.}
Fig.~\ref{fig:PCM} compares results with and without PCM.
With PCM, background textures become more coherent, while
subjects retain their stylized details and remain distinguishable
from their surroundings.
The historical spatial cost favors candidates near previously
accepted matches, limiting texture displacement as matching
affinities change.
Fig.~\ref{fig:detail} complements this ablation by comparing
the complete C$^2$Style framework with CoCoDiff~\cite{nie2026cocodiff} across rounds.
The results show clearer separation between foreground and
background during continued stylization, suggesting less
accumulation of semantic confusion.
\begin{figure}[t!]
	\centering
	\includegraphics[width=\columnwidth]{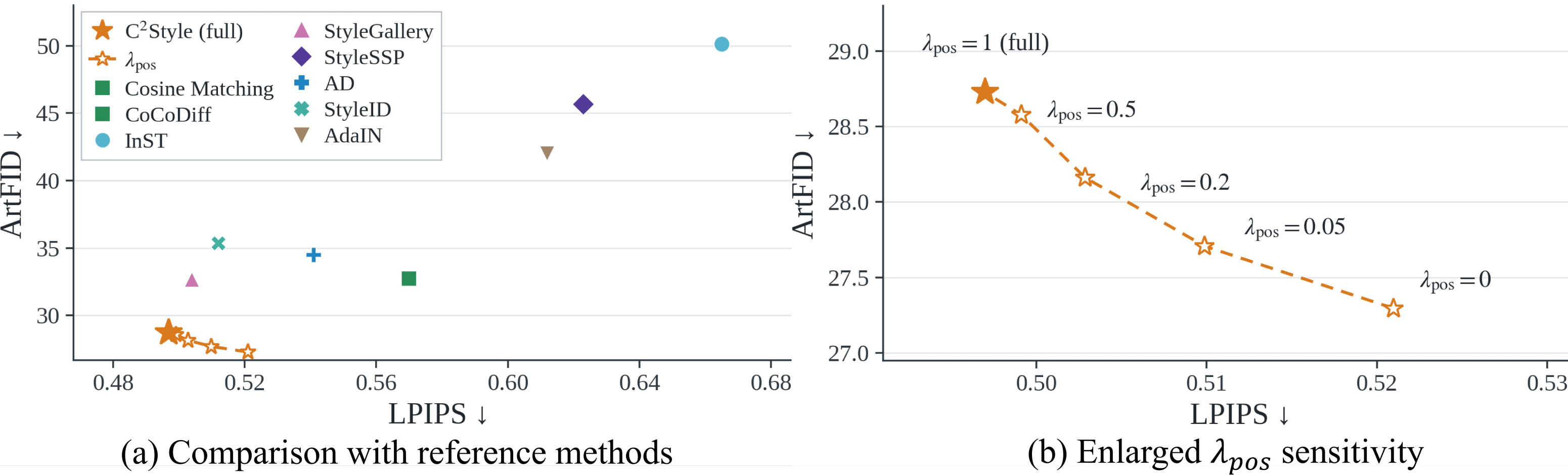}
	\caption{\textbf{Quantitative comparison and positional sensitivity.}
		(a) Comparison with reference methods using LPIPS and ArtFID.
		(b) Increasing $\lambda_{\mathrm{pos}}$ reduces LPIPS
		but raises ArtFID, illustrating the effect of stronger positional
		regularization.}
	\label{fig:point}
\end{figure}
\begin{figure}[t!]
	\centering
	\includegraphics[width=\columnwidth]{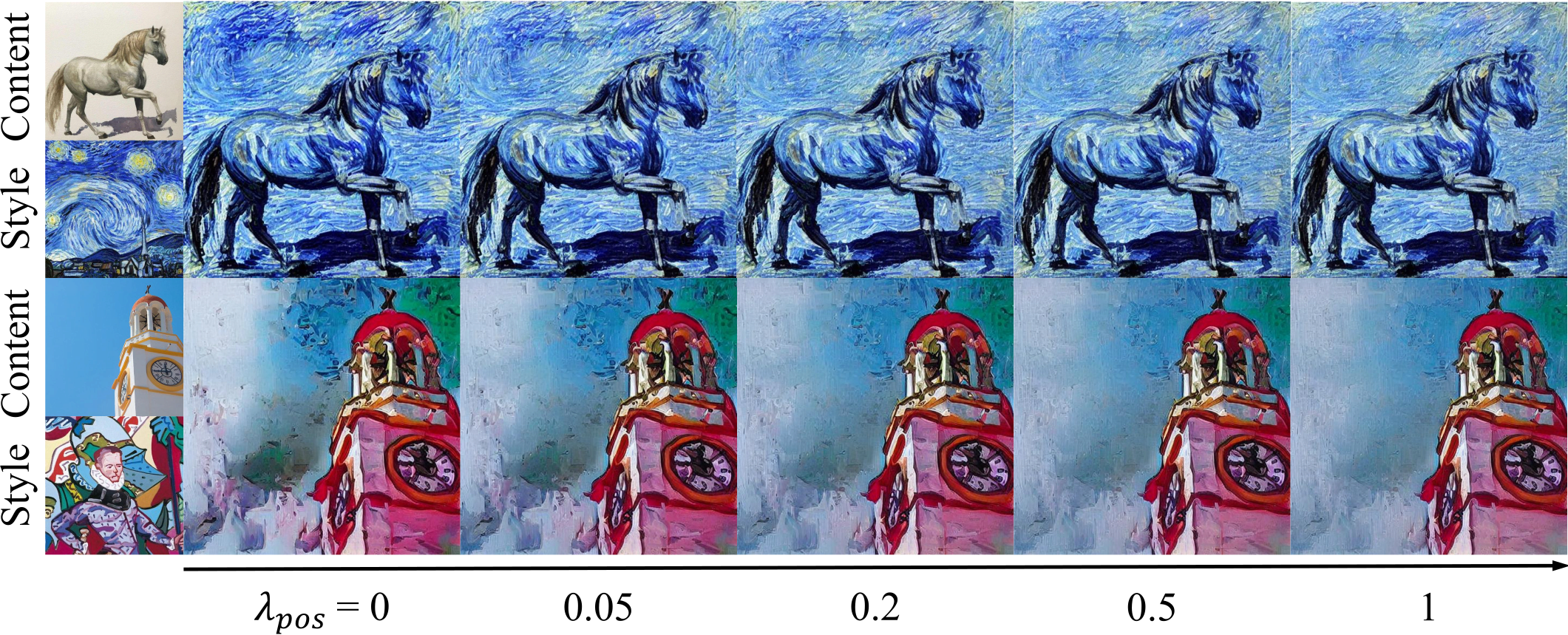}
	\caption{\textbf{Sensitivity to positional regularization.}
	}
	\label{fig:positional_sensitivity}
\end{figure}
\begin{table}[t]
	\centering
	\small
	\setlength{\tabcolsep}{3pt}
	\caption{\textbf{Performance across backbones.}
		The default configuration is shared by both groups. }
	\label{tab:backbone_generality}
	\begin{tabular*}{\linewidth}{@{\extracolsep{\fill}}llccc@{}}
		\toprule
		Feature extractor & Generator
		& ArtFID$\downarrow$
		& LPIPS$\downarrow$
		& CFSD$\downarrow$ \\
		\midrule
		
		\multicolumn{5}{l}{\textit{Different feature extractors}} \\
		DIFT (SD2.1) & SD1.4
		& \textbf{28.726} & 0.497 & \textbf{0.628} \\
		DINOv2 (ViT-B/14) & SD1.4
		& 30.349 & \textbf{0.485} & 0.661 \\
		DINOv3 (ViT-B/16) & SD1.4
		& \underline{29.811} & \underline{0.489} & \underline{0.650} \\
		
		\midrule
		\multicolumn{5}{l}{\textit{Different generative backbones}} \\
		DIFT (SD2.1) & SD1.4
		& \underline{28.726} & \underline{0.497} & \textbf{0.628} \\
		DIFT (SD2.1) & SD1.5
		& \textbf{27.622} & \textbf{0.473} & \underline{0.647} \\
		DIFT (SD2.1) & SD2.1
		& 29.825 & 0.569 & 0.785 \\
		DIFT (SD2.1) & SDXL
		& 35.094 & 0.583 & 0.733 \\
		
		\bottomrule
	\end{tabular*}
\end{table}
 	
\noindent\textbf{Sensitivity to Positional Regularization.}
Fig.~10(a) compares C$^2$Style with the reference
methods in terms of LPIPS and ArtFID, while Fig.~10(b)
examines the effect of the positional weight
$\lambda_{\mathrm{pos}}$.
Increasing $\lambda_{\mathrm{pos}}$ from 0 to 1
reduces LPIPS from 0.522 to 0.497, while ArtFID
increases from 27.401 to 28.726.
This trend reveals a trade-off between content
preservation and style fidelity.
As illustrated in ~\ref{fig:positional_sensitivity}, stronger positional
regularization promotes more coherent texture placement
and clearer separation between foreground and background.
We set $\lambda_{\mathrm{pos}}=1$ to prioritize
content preservation and spatial consistency
during iterative stylization.

\subsubsection{Sensitivity to Backbone Choice}

The configurations in Table~\ref{tab:backbone_generality}
vary either the feature extractor or the generator.
We keep the image pairs, evaluation protocol, CCM
objective, and refinement procedure fixed.

\noindent\textbf{Feature Extractors.}
With SD1.4~\cite{rombach2022ldm} as the generator,
we compare DIFT~\cite{tang2023dift} descriptors from
SD2.1 with patch features from DINOv2~\cite{oquab2024dinov2}
and DINOv3~\cite{simeoni2025dinov3}.
In each configuration, we use the same extractor to
build the conflict graph from the original content image
and to match the current content image to the mediator
in each round.
We align the feature maps to the matching grids and
normalize each descriptor before matching.

\noindent\textbf{Generative Backbones.}
With SD2.1 fixed as the DIFT backbone, we compare
SD1.4, SD1.5, SD2.1~\cite{rombach2022ldm}, and
SDXL~\cite{podell2024sdxl} as generators.
Each generator first constructs the mediator and then
synthesizes the stylized image using the refined
correspondences. With DIFT fixed, SD1.5 achieves the lowest
ArtFID and LPIPS, while SD1.4 yields the
lowest CFSD.

\section{Conclusion}
\label{sec:conclusion}
Even matches with high cosine similarity can cause
semantic confusion when dissimilar regions share
the same reference texture.
We introduced C$^2$Style to address this issue in
diffusion style transfer without additional training.
CAM calibrates match scores and discourages such sharing,
while PCM uses previous matches to stabilize texture
placement across rounds.
We also introduced CSR to quantify reference patch
sharing between foreground and background.
On 900 image pairs, C$^2$Style outperformed all seven
baselines on ArtFID and CFSD.

\section*{LLM Usage Statement}

We used large language models (LLMs) to assist with
code debugging, manuscript preparation, and \LaTeX{}
formatting. They also helped refine the English prose,
correct grammatical errors, and improve the clarity
and readability of the manuscript.

\clearpage

{\small
  \bibliographystyle{ieeenat_fullname}
  \bibliography{main}
}

\clearpage
\appendix
\twocolumn[\preprintappendix]
\normalfont\normalsize

\section{Algorithm and Optimization}
\label{sec:app_algorithm}

\subsection{Stylization Procedure}
\label{sec:app_overall}

Algorithm~\ref{alg:c2style} describes inference at one resolution.
We build a graph of dissimilar content locations for each
grid and cache the reference keys and values. The graphs,
cache and model weights stay fixed across rounds.

Following CoCoDiff~\cite{nie2026cocodiff}, we use reverse
transfer to construct a mediator with the current content
appearance and the reference layout. CAM adapts local
scaling~\cite{conneau2018word} to calibrate the cosine scores.
PCM uses the previous round's accepted matches to compute
spatial costs. The refined indices select reference features,
and their raw cosine scores determine injection weights.
Both stay fixed during denoising.

\ifdefined\thealgorithm\else\newcounter{algorithm}\fi
\par\medskip
\noindent\begin{minipage}{\linewidth}
	\small
	\refstepcounter{algorithm}\label{alg:c2style}
	\setlength{\tabcolsep}{0pt}
	\renewcommand{\arraystretch}{1.08}
	\begin{tabular*}{\linewidth}{@{}r@{\enspace}l@{\extracolsep{\fill}}l@{}}
		\toprule
		\multicolumn{3}{@{}l}{\textbf{Algorithm \thealgorithm.} Iterative stylization with C$^2$Style}\\
		\midrule
		\multicolumn{3}{@{}l}{\textbf{Input} Original content $I_c^{(0)}$, reference $I_s$, round limit $r_{\max}$}\\
		\addlinespace[2pt]
		1 & Build $\mathcal E_{\mathrm{base}}^-$ from $\boldsymbol F_c^{(0)}$ and cache reference features. &\\
		2 & Set $\mathcal A_j^{(-1)}\gets\varnothing$ for each reference index $j$. &\\
		3 & \textbf{for} $r=0,\ldots,r_{\max}-1$ \textbf{do} &\\
		4 & \quad $I_m^{(r)}\gets\mathcal T_\theta(I_s,I_c^{(r)})$ &\\
		5 & \quad Compute $S^{(r)}$ and $R^{(r)}$ from $\boldsymbol F_c^{(r)}$ and $\boldsymbol F_m^{(r)}$. &\\
		6 & \quad Compute $D^{(r)}$ from $\{\mathcal A_j^{(r-1)}\}_j$. &\\
		7 & \quad $B^{(r)}\gets R^{(r)}-\lambda_{\mathrm{pos}}D^{(r)}$ &\\
		8 & \quad Refine $m^{(r)}$ and obtain $\boldsymbol\Omega^{(r)}$ (Sec.~\ref{sec:app_refinement}). &\\
		9 & \quad Retrieve $s_i^{(r)}\gets S_{i,m^{(r)}(i)}^{(r)}$ at each location $i$. &\\
		10 & \quad Generate $I_{\mathrm{out}}^{(r)}$ using $m^{(r)}$, $s^{(r)}$ and the cache. &\\
		11 & \quad Update the selected round $b$ (Sec.~\ref{sec:app_selection}). &\\
		12 & \quad \textbf{if} the stopping criterion holds \textbf{then break} &\\
		13 & \quad Update $\{\mathcal A_j^{(r)}\}_j$ from $m^{(r)}$ and $\boldsymbol\Omega^{(r)}$. &\\
		14 & \quad $I_c^{(r+1)}\gets I_{\mathrm{out}}^{(r)}$ &\\
		15 & \textbf{return} $I_{\mathrm{out}}^{(b)}$ &\\
		\bottomrule
	\end{tabular*}
\end{minipage}
\par\medskip

\subsection{Discrete Correspondence Refinement}
\label{sec:app_refinement}

We fix the round $r$ and omit its superscript on the scores.
Let $m_0(i)=\arg\max_j B_{ij}$ denote the initial match at
content location $i$. We accept a location only if its match
passes the threshold on the raw cosine similarity,
\begin{equation}
	\boldsymbol\Omega_{\mathrm{init}}^{(r)}
	= \{i \mid S_{i,m_0(i)} \geq \tau_{\mathrm{match}}\}.
	\label{eq:app_initial_acceptance}
\end{equation}
The active graph $\mathcal E_r^-$ contains the $M_r$ edges of
$\mathcal E_{\mathrm{base}}^-$ with both endpoints in this set.
Let $\mathcal T_i$ index the $\min(K_{\mathrm{cand}},N_m)$
largest entries in row $i$ of $B$. For each accepted location,
we fix the candidate set
\begin{equation}
	\mathcal J_i = \{m_0(i)\}
	\cup \{j \in \mathcal T_i \mid S_{ij}\geq\tau_{\mathrm{match}}\}.
	\label{eq:app_candidate_set}
\end{equation}
Every candidate passes the same threshold. Since rejected
locations remain fixed, refinement preserves the accepted set
$\boldsymbol\Omega^{(r)}=\boldsymbol\Omega_{\mathrm{init}}^{(r)}$
even when it changes the selected features and their weights.

For $M_r>0$, the objective combines the unary score
$B=R-\lambda_{\mathrm{pos}}D$ with the penalty for sharing
a reference index across an active edge,
\begin{equation}
	\begin{aligned}
		\mathcal E^{(r)}(m)
		={}&-\frac{1}{N_c}\sum_{i=1}^{N_c}B_{i,m(i)}\\
		&+\frac{\lambda_{\mathrm{reu}}}{M_r}
		\sum_{(i,u)\in\mathcal E_r^-}\mathbf 1[m(i)=m(u)].
	\end{aligned}
	\label{eq:app_rewritten_energy}
\end{equation}
Let $\mathcal N_r^-(i)$ be the neighbors of $i$ in the active
graph. The number currently assigned to index $j$ and the
resulting local score are
\begin{align}
	C_i(j;m) &= \sum_{u\in\mathcal N_r^-(i)}\mathbf 1[m(u)=j],
	\label{eq:app_neighbor_count}\\
	g_i(j;m) &= B_{ij}
	-\lambda_{\mathrm{reu}}\frac{N_c}{M_r}C_i(j;m).
	\label{eq:app_update_score}
\end{align}
Starting from $m_0$, we visit accepted locations sequentially.
At each location, we choose the candidate with the highest
$g_i$ and change the assignment only if the score strictly
increases. Later updates use the revised neighbor counts.

For example, two background locations without an edge
between them can share a reference index without incurring
a penalty for that pair. A foreground location connected
to both would incur two conflicts by choosing the same
index. Whether it switches to another index depends on
the difference between the unary scores.

\noindent\textbf{Energy decrease.}
Changing $a=m(i)$ to $j$ affects only the unary term at $i$
and its incident edges. Let $\Delta C_i=C_i(j;m)-C_i(a;m)$
denote the change in the number of conflicts at $i$. Since
each edge is counted once, the energy changes by
\begin{equation}
	\begin{aligned}
		\Delta\mathcal E^{(r)}
		&=-\frac{B_{ij}-B_{ia}}{N_c}
		+\frac{\lambda_{\mathrm{reu}}}{M_r}\Delta C_i\\
		&=-\frac{g_i(j;m)-g_i(a;m)}{N_c}.
	\end{aligned}
	\label{eq:app_energy_change}
\end{equation}
The factor $N_c/M_r$ accounts for the two normalizations in
Eq.~\eqref{eq:app_rewritten_energy}. Each accepted update
strictly decreases the energy, so the finite set of assignments
cannot cycle. A full sweep without changes establishes a
coordinatewise minimum over the candidates. We stop at this
point or after $Q$ sweeps, whichever occurs first.

\subsection{Boundary Cases}
\label{sec:app_boundary_cases}

We set $D_{ij}^{(r)}=0$ for any index $j$ without historical
support. Thus $B=R$ in the first round. Calibration uses
$\min(k,N_c)$ neighbors.

If $M_r=0$, there is no sharing penalty. We retain $m_0$,
which maximizes the unary score at each location. An empty
accepted set disables local injection for that grid. Ties leave
the current match unchanged.

\section{Implementation and Evaluation}
\label{sec:app_implementation}

\subsection{Inference Settings}
\label{sec:app_implementation_details}

Table~\ref{tab:app_default_settings} summarizes inference on
one NVIDIA RTX~4090. We use SD1.4~\cite{rombach2022ldm}
for generation and extract DIFT features~\cite{tang2023dift}
from upsampling blocks 1 and 2 of SD2.1. At each location,
we average eight feature samples and normalize the result to
unit length. The SD2.1 extraction timestep is independent
of the DDIM schedule~\cite{song2021ddim} for generation.

\begin{table}[t]
	\centering
	\caption{\textbf{Default settings for C$^2$Style.}
		The two thresholds follow the order of the matching grids.}
	\label{tab:app_default_settings}
	\small
	\renewcommand{\arraystretch}{1.08}
	\begin{tabular*}{\linewidth}{@{\extracolsep{\fill}}ll@{}}
		\toprule
		Parameter & Setting \\
		\midrule
		Generator & SD1.4 \\
		Feature extractor & DIFT (SD2.1) \\
		Input resolution & $512\times512$ \\
		DDIM schedule & 50 steps, $\eta=0$ \\
		Extraction timestep $t^\star$ & 261 \\
		\addlinespace
		Matching grids & $32\times32$, $64\times64$ \\
		Cosine thresholds $\tau_{\mathrm{match}}$ & $0.40$, $0.55$ \\
		Neighborhood size $k$ & 10 \\
		Conflict threshold $\delta_{\mathrm{neg}}$ & $0.20$ \\
		Sharing weight $\lambda_{\mathrm{reu}}$ & $0.05$ \\
		Positional weight $\lambda_{\mathrm{pos}}$ & $1$ \\
		Candidates $K_{\mathrm{cand}}$ & 8 \\
		Refinement sweeps $Q$ & 2 \\
		\addlinespace
		Local injection weight & $0.6(s_i^{(r)})^2$ \\
		Query retention $\gamma$ & $0.75$ \\
		Attention logit scale $T$ & $1.5$ \\
		\bottomrule
	\end{tabular*}
\end{table}

We store the accepted locations of each reference index in
normalized content coordinates. Each grid has its own spatial
support, which we update only between rounds. PCM first
uses this information in the second round.

Before denoising, AdaIN~\cite{huang2017adain} aligns the
channel statistics of the initial latent with those of the
reference. We inject cached keys and values into the self-attention
layers of decoder blocks 6--8 and 9--11, counting from zero.
Injection spans all 49 updates of the 50-step schedule, from
index 48 to 0. Inversion and generation use an empty prompt,
a guidance scale of 1 and seed 22.

At accepted locations, we use the original cosine similarity
of the refined match to weight the cached features. The
component ablations keep the diffusion settings, injection
layers and round selection rule fixed.

\subsection{Round Selection}
\label{sec:app_selection}

The current controller (V4) selects an output from at most
four rounds. We describe the V4 rule below.

As in CoCoDiff~\cite{nie2026cocodiff}, we use Sobel edges
and Gram matrices to assess content and style. We evaluate
each output at $256\times256$. The content error $E_r$
measures the mean absolute change in grayscale Sobel
magnitudes relative to the original image.

We also measure the mean squared change $D_r$ in spatial
self-similarity. We pool $\mathrm{relu3\_4}$ features from
VGG19~\cite{simonyan2015very} to $8\times8$, normalize
each descriptor and compute all pairwise similarities.
This scalar differs from the PCM cost matrix $D^{(r)}$.

We compute Gram matrices~\cite{gatys2016image} at
$\mathrm{relu1\_2}$, $\mathrm{relu2\_2}$, $\mathrm{relu3\_4}$
and $\mathrm{relu4\_4}$. The style error $S_r$ averages the
layer errors after normalization by the corresponding
reference statistics. We log the RGB Gram error separately.

We index rounds from zero, as in Algorithm~\ref{alg:c2style},
and initially select the first output ($b=0$). For each later
round $r$, we compare the candidate with both the first and
the currently selected output. For each $a\in\{0,b\}$,
the candidate must satisfy
\begin{equation}
	\begin{aligned}
		E_r-E_a &\leq 0.075,\\
		(E_r-E_a)/\max(E_a,\epsilon) &\leq 0.35,\\
		D_r-D_a &\leq \max(0.015,0.35D_a),
	\end{aligned}
	\label{eq:app_v4_content_guards}
\end{equation}
where $\epsilon=10^{-8}$. The relative gain in style fidelity
is $g_r=(S_b-S_r)/\max(S_b,\epsilon)$. If any bound fails
or the gain is below $2\%$, we stop and return the previous
selection. Otherwise we set $b=r$. A gain of at least $5\%$
allows another round if the budget permits. A smaller
accepted gain ends the process with the new selection.

\subsection{Data and Comparison Settings}
\label{sec:app_comparison_settings}

We pair 30 COCO images~\cite{lin2014coco} with 30 WikiArt
references~\cite{tan2019artgan} to form 900 fixed pairs.
The archive identifies the images but omits their original
dataset splits.

All methods receive the same RGB images, center cropped
to squares and resized to $512\times512$ with Lanczos
interpolation. We resize StyleSSP outputs from
$1024\times1024$ to the evaluation resolution in the same way.

Table~\ref{tab:app_native_settings} lists the settings for our
qualitative comparisons. 

\begin{table*}[t]
	\centering
	\caption{\textbf{Baseline settings for qualitative comparisons.}
		AD denotes Attention Distillation. Seeds are fixed within each method.}
	\label{tab:app_native_settings}
	\small
	\setlength{\tabcolsep}{3pt}
	\renewcommand{\arraystretch}{1.14}
	\begin{tabular*}{\textwidth}{@{\extracolsep{\fill}}llrp{0.63\textwidth}@{}}
		\toprule
		Method & Backbone & Seed & Generation settings \\
		\midrule
		StyleSSP~\cite{xu2025stylessp} & SDXL~\cite{podell2024sdxl} & 1234 &
		\raggedright 50 inversion and 50 sampling steps. We fix the content and style captions before generation. \tabularnewline
		\addlinespace[3pt]
		StyleID~\cite{chung2024styleid} & SD1.4 & 22 &
		\raggedright 50 steps for inversion and sampling, $\gamma=0.75$ and $T=1.5$. \tabularnewline
		\addlinespace[3pt]
		StyleGallery~\cite{he2026stylegallery} & SD1.5 & 42 &
		\raggedright 15 noise steps, 150 optimization steps and a content ratio of $0.26$. We enable depth guidance and disable SAM. \tabularnewline
		\addlinespace[3pt]
		CoCoDiff~\cite{nie2026cocodiff} & SD1.4 & 22 &
		\raggedright DIFT from SD2.1, 50 diffusion steps, $\gamma=0.75$ and $T=1.5$. Key and value weights are both $0.6$, with cosine thresholds of $0.40$ and $0.55$. \tabularnewline
		\addlinespace[3pt]
		AD~\cite{zhou2025attentiondistillation} & SD1.5 & 42 &
		\raggedright 200 steps, learning rate $0.05$, content weight $0.25$, layer range $(10,16)$. \tabularnewline
		\addlinespace[3pt]
		AdaIN~\cite{huang2017adain} & VGG & --- &
		\raggedright Pretrained encoder and decoder with $\alpha=1$ at $512\times512$ on CPU. \tabularnewline
		\addlinespace[3pt]
		InST~\cite{zhang2023inst} & SD1.4 & 50 &
		\raggedright 50 DDIM steps, strength $0.7$, guidance scale 10 and latent AdaIN. \tabularnewline
		\bottomrule
	\end{tabular*}
\end{table*}

We also compare C$^2$Style with four image generators
identified by their interface labels as Kling 4.0,
Qwen 3.0, Nano Banana 2, and GPT-6.1-Sol.
For each image pair, all four systems receive the same
inputs in the same order along with the following prompt
.

\begin{quote}
	\itshape
	\textbf{Use the two images provided as inputs.
	Please perform style transfer using the first image
	as the content image and the second as the style
	reference. Return the stylized image.}
\end{quote}

We generate one output per system for each image pair
and use it solely for qualitative comparison.

\subsection{Evaluation Metrics}
\label{sec:app_evaluation_metrics}

We evaluate the final output of each pair at $512\times512$.
Lower values are better for all four metrics. Round selection
uses separate criteria (Sec.~\ref{sec:app_selection}).

\noindent\textbf{Style and content distances.}
For FID~\cite{heusel2017fid}, we compare the empirical
feature distributions of all 900 outputs and the 30 distinct
style references, each counted once. We use the ArtInception
encoder from ArtFID~\cite{wright2022artfid} to extract 2,048
features per image from RGB values in $[0,1]$ without
ImageNet normalization.
We compute LPIPS~\cite{zhang2018lpips} (v0.1) with
AlexNet~\cite{krizhevsky2012imagenet} on RGB values in
$[-1,1]$, averaging the distances between the outputs and
their original content images.
ArtFID combines the two distances,
\begin{equation}
	\operatorname{ArtFID}
	= (1+\operatorname{FID}_{\mathrm{art}})
	(1+\overline{\operatorname{LPIPS}}).
	\label{eq:app_artfid}
\end{equation}

\noindent\textbf{Spatial structure.}
CFSD~\cite{chung2024styleid} compares the relationships
between patches. We use ImageNet normalization and extract
VGG19 features at $\mathrm{relu3\_1}$. Let $\Psi(I)$ be the
matrix of $P=128\times128$ patch descriptors with $d=256$
channels, and let $\widehat\Psi(I)=\Psi(I)/d$. Applying
softmax to each row gives
\begin{equation}
	H(I) = \operatorname{softmax}
	\bigl(\widehat\Psi(I)\widehat\Psi(I)^\top\bigr).
	\label{eq:app_patch_correlation}
\end{equation}
For content $I_c^{(0)}$ and output $I_{\mathrm{out}}$, we follow
the released StyleID code and sum over patches,
\begin{equation}
	\operatorname{CFSD}
	= \sum_{p=1}^P D_{\mathrm{KL}}\!
	\left(H(I_c^{(0)})_{p,:}\,\|\,H(I_{\mathrm{out}})_{p,:}\right).
	\label{eq:app_cfsd}
\end{equation}
Equation~(7) in StyleID~\cite{chung2024styleid} averages
over $P$ patches. The released code omits the factor $1/P$.
We average the resulting sums over all 900 pairs.

These metrics aggregate differences across images or patches.
The user study separately assesses whether transferred
textures obscure the boundary between subject and background.

\noindent\textbf{Cross-region sharing rate.}
We estimate reference correspondences from the
final stylized images using frozen VGG19
features~\cite{simonyan2015very}.
Foreground and background labels are obtained
from the original content image and remain fixed
across methods.

Let $f_j$ and $b_j$ denote the numbers of
foreground and background patches matched to
reference patch $j$, respectively.
We define the cross-region sharing rate as
\begin{equation}
	\mathrm{CSR}
	= \frac{\sum_j f_j b_j}
	{\sum_j \binom{f_j+b_j}{2}}\cdot 100\%.
	\label{eq:app_csr}
\end{equation}
We compute CSR independently on $32\times32$
and $64\times64$ grids and report their
arithmetic mean.
A lower CSR indicates that a smaller fraction
of pairs sharing a reference match span the
foreground and background.

\section{User Study}
\label{sec:app_user_study}

\begin{figure*}[!t]
	\centering
	\includegraphics[width=\textwidth,height=0.37\textheight,keepaspectratio]{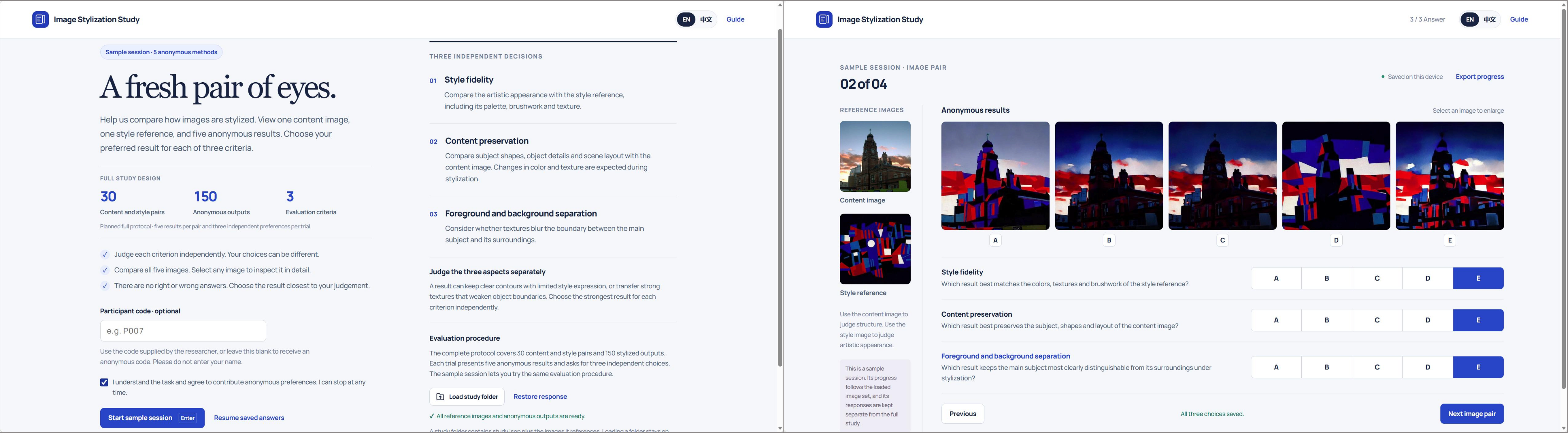}
	\caption{\textbf{User study interface.}
		Participants select one of five anonymous outputs for each criterion.}
	\label{fig:app_user_study_interface}
\end{figure*}

The blinded study is designed for 30 participants. We randomly
sample 30 pairs from the evaluation set, giving 150 stylized
images across five methods. Each trial presents a
content image, a style reference and five outputs from
C$^2$Style, StyleID~\cite{chung2024styleid},
StyleGallery~\cite{he2026stylegallery},
CoCoDiff~\cite{nie2026cocodiff} and
AD~\cite{zhou2025attentiondistillation}. The interface labels
the outputs A through E and hides method identities
(Fig.~\ref{fig:app_user_study_interface}). We randomize the
trial order and output positions for each participant. Positions
remain fixed throughout a trial.

Participants can enlarge the images, choose a different
output for each criterion and revise their choices before
submission. Each completed questionnaire contains 90 choices.

For style fidelity, participants judge how closely the output
reproduces the colors, textures and brushwork of the reference.
For content preservation, they assess object shapes and scene
layout. For foreground and background separation, they judge
whether transferred textures obscure the boundary between
the subject and its surroundings. A lightly stylized image
can preserve a clear boundary while reproducing little of the
reference texture. Asking about style fidelity separately
makes this distinction explicit.

Let $y_{p,i}^{(c)}$ be the method that participant $p$ selects
for pair $i$ under criterion $c$. For $N$ completed
questionnaires with $M$ pairs each, the selection rate for
method $k$ is
\begin{equation}
	P_{k,c}=\frac{1}{NM}\sum_{p=1}^{N}\sum_{i=1}^{M}
	\mathbf{1}\!\left[y_{p,i}^{(c)}=k\right].
	\label{eq:app_user_preference}
\end{equation}
The five rates sum to one for each criterion before rounding.
The last column of \CSTstudy{} reports the
mean of the three rates for each method.
\begin{table}[htbp]
	\centering
	\caption{\textbf{Ablation of Conflict-Aware Matching.}
		}
	\label{tab:cam_ablation}
	\footnotesize
	\setlength{\tabcolsep}{1.5pt}
	\renewcommand{\arraystretch}{1.1}
	\begin{tabular*}{\linewidth}
		{@{\extracolsep{\fill}}lccccc@{}}
		\toprule
		Configuration & FID$\downarrow$ & LPIPS$\downarrow$ &
		ArtFID$\downarrow$ & CFSD$\downarrow$ & CSR (\%)$\downarrow$  \\
		\midrule
	Cosine matching & 19.853 & 0.570 & 32.739 & 0.651 & 10.845\\
	Calibration only & \underline{17.296} & \underline{0.523} &
	\underline{27.865} & \underline{0.639} & 10.364 \\
	Penalty only & 19.057 & 0.556 & 31.209 & 0.647 & \underline{9.827}\\
	CAM (both) & \textbf{17.003} & \textbf{0.522} &
	\textbf{27.401} & \textbf{0.634} & \textbf{9.632} \\
		\bottomrule
	\end{tabular*}
\end{table}

\begin{figure}[!t]
	\centering
	\includegraphics[width=0.9\columnwidth]{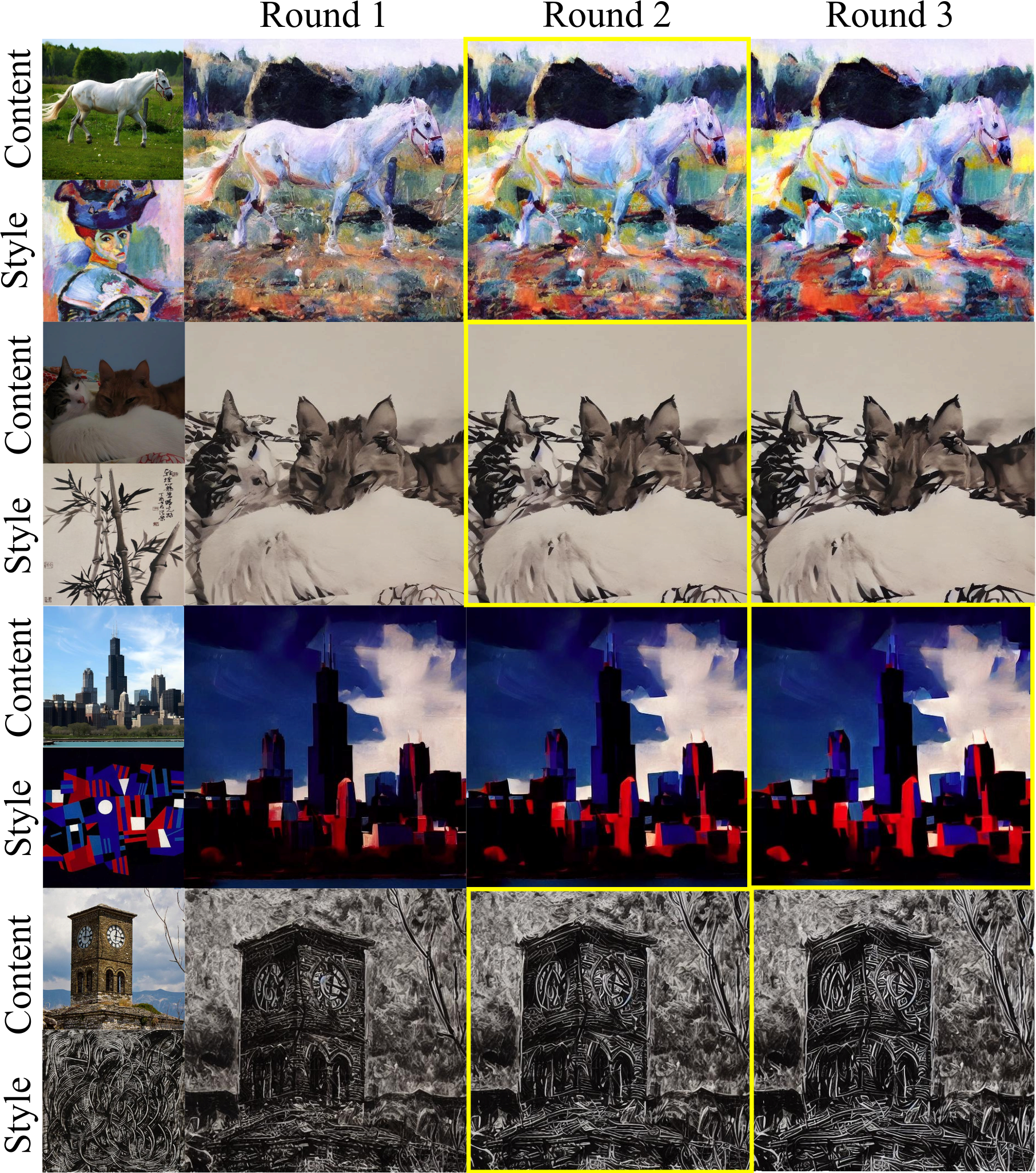}
	\caption{\textbf{Adaptive round selection in C$^2$Style.}
		Each row shows a content image and its style reference
		on the left, followed by the outputs of three successive
		stylization rounds.
		 \textcolor{yellow!90!black}{Yellow frames} indicate the outputs selected by the
		stopping criterion.}
	\label{fig:round_selection}
\end{figure}

\begin{figure*}[!t]
	\centering
	\includegraphics[width=0.57\textwidth]{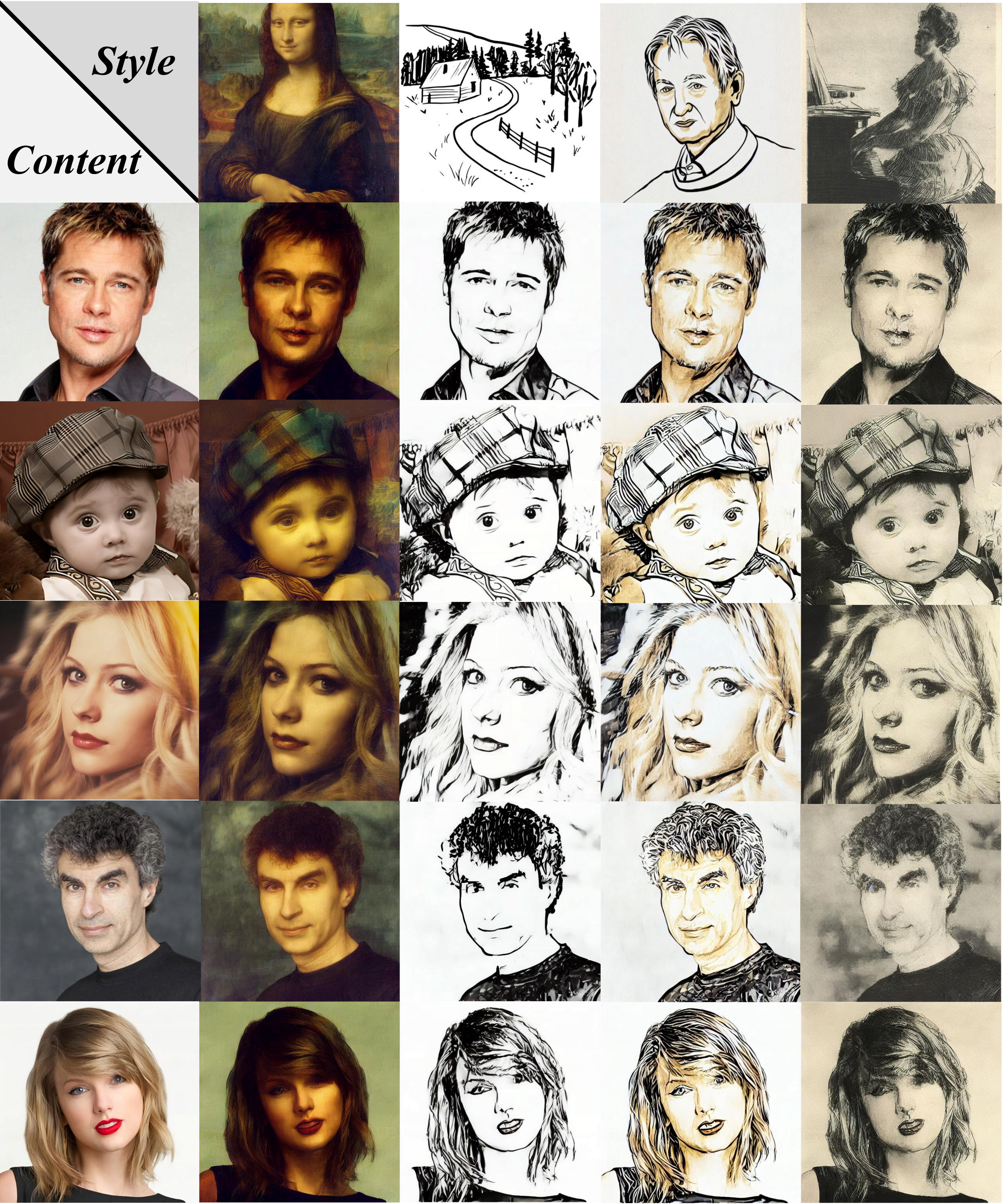}
	\caption{\textbf{Portrait stylization with C$^2$Style.}
		The grid pairs six portraits (first column) with four
		style references (top row).}
	\label{fig:additional_portraits}
\end{figure*}

\section{Ablation of CAM Components}
\label{sec:cam_ablation}

For a given reference index $j$, neighborhood calibration
subtracts the same offset $\rho_j^{(r)}/2$ from the scores
of all content locations. The sharing penalty further
considers which content locations select $j$, penalizing
only those pairs connected in the dissimilarity graph.
We examine whether this pairwise constraint reduces
cross-region sharing beyond neighborhood calibration alone.

We vary the two components independently with PCM disabled
(Table~\ref{tab:cam_ablation}). We use either raw cosine
similarities $S^{(r)}$ or calibrated scores $R^{(r)}$
with $k=10$. For each scoring rule, we set
$\lambda_{\mathrm{reu}}$ to $0$ or $0.05$ while keeping
the diffusion settings, matching thresholds, and round
selection rule fixed.

Neighborhood calibration alone reduces ArtFID from
32.739 to 27.865, accounting for most of the improvement
achieved by CAM. The sharing penalty alone yields a
lower CSR than calibration alone (9.827\% vs.\ 10.364\%).
Combining both components further reduces ArtFID to
27.401 and CSR to 9.632\%, suggesting that considering
the relationships between content locations sharing
the same reference feature helps limit cross-region
sharing beyond neighborhood calibration alone.

\section{Adaptive Round Selection}
\label{sec:adaptive_round_selection}
As shown in Fig.~\ref{fig:round_selection}, the selected
round varies across image pairs.
Further stylization can enhance reference colors and
textures but may also compromise structural details.
C$^2$Style adaptively selects the output for each pair
by balancing improvements in style fidelity against
changes in content structure.
\section{Additional Qualitative Results}
\label{sec:additional_qualitative}

\begin{figure*}[!t]
	\centering
	\includegraphics[width=0.8\textwidth]{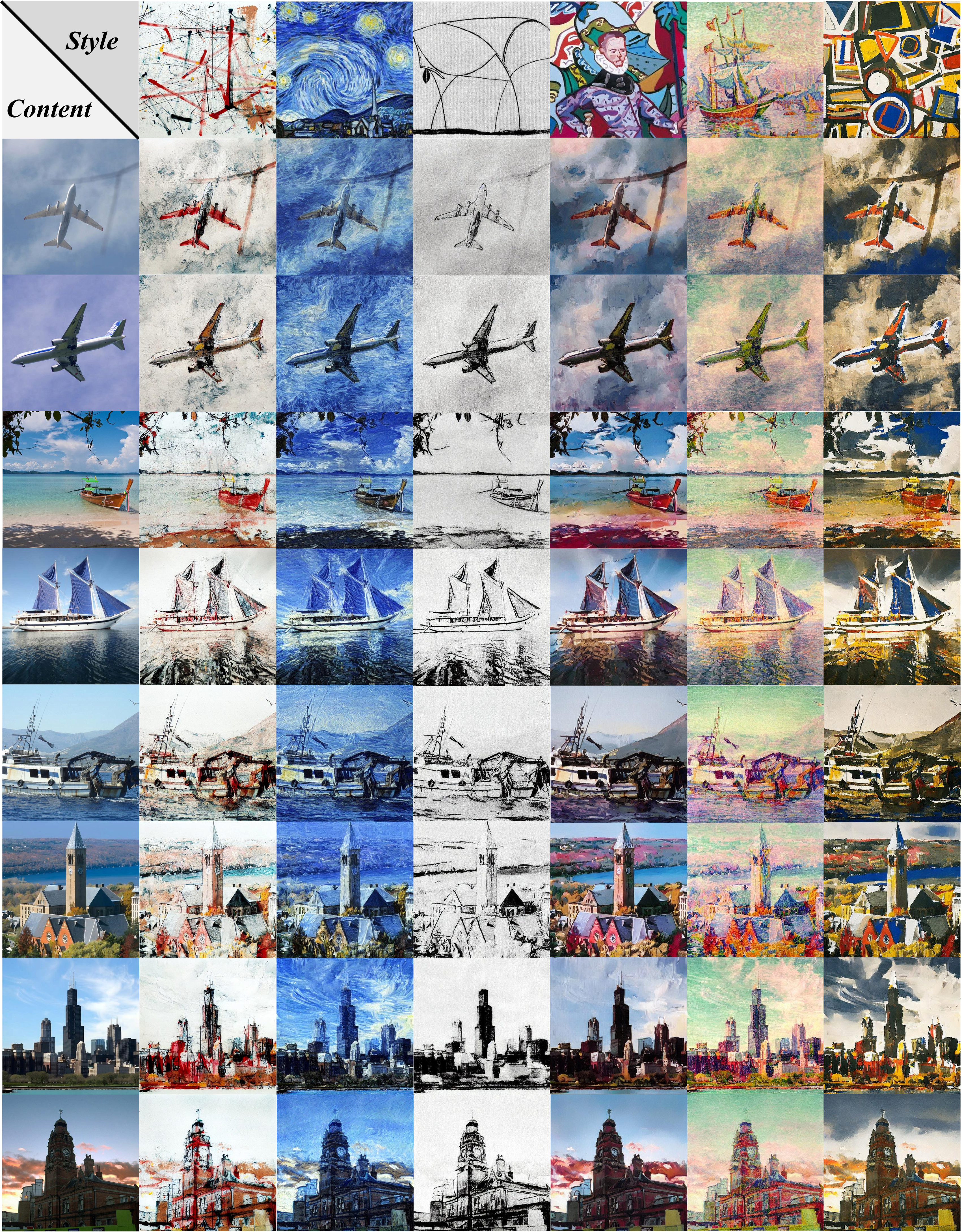}
	\caption{\textbf{Stylization of outdoor scenes with C$^2$Style.}
		The grid pairs eight photographs of aircraft, boats, and
		buildings (first column) with six style references (top row).}
	\label{fig:additional_scenes}
\end{figure*}

In Fig.~\ref{fig:additional_portraits}, C$^2$Style preserves
facial contours across styles ranging from softly shaded
paintings to line drawings.
With the landscape sketch as the reference, sparse lines
trace the eyes and lips, while denser strokes define the hair.
In Fig.~\ref{fig:additional_scenes}, the blue brushstrokes
of the second reference appear in both the foreground and
the sky, yet the outlines of the aircraft and sails remain
distinct.

\section{Limitations and Discussion}
\label{sec:app_limitations}

CAM can miss conflicts when the subject and background
have similar descriptors or when sampling omits a pair.
It can also penalize valid sharing within a single object.

PCM can reinforce an early mismatch by favoring the
wrong region in later rounds. Strong spatial penalties and
a limited candidate set can hinder correction. The sweep
limit can also stop refinement before convergence. Each
additional round requires mediator construction, feature
extraction, matching and diffusion sampling.

\end{document}